\documentclass[10pt,twocolumn,letterpaper]{article}
\usepackage[pagenumbers]{cvpr}      %

\usepackage{cuted} %

\usepackage{currfile} %

\usepackage{caption} %
\usepackage{comment} %

\newif\ifnewmethod

\newmethodtrue   %

\usepackage{pifont}

\usepackage{tabularx}
\usepackage{amsmath,amssymb,booktabs,graphicx}
\usepackage{adjustbox}
\usepackage{xcolor}

\definecolor{cvprblue}{rgb}{0.21,0.49,0.74}
\usepackage[pagebackref,breaklinks,colorlinks,allcolors=cvprblue]{hyperref}
\newcommand{\supppart}[1]{\par\vspace{1.5ex}\noindent{\large\bfseries #1}\par\vspace{0.5ex}}
\newcommand{\rsel}{\rho_{\mathrm{sel}}}
\def\confName{CVPR}
\def\confYear{2027}

\title{PACE: Probabilistic Atom Coding and Entropy-Aware Selection for\\Zero-Shot Codebook-Based Video Compression}

\author{Mattia Mondino \qquad Gabriele Spadaro \qquad Marco Grangetto \qquad Attilio Fiandrotti\\
Computer Science Department, University of Turin, Italy}

\begin{document}
\maketitle
\begin{abstract}
Zero-shot codebook-based video codecs turn a pretrained diffusion model into a codec.
At every denoising step, the encoder selects a few noise vectors, called \emph{atoms}, from a codebook shared with the decoder.
Their indices and signs form the bitstream and steer the denoising toward the input video.
Existing codecs, such as GVCC, write these indices and signs with fixed-length codes, so every selection costs the same number of bits.
They also select the atoms only by their alignment with the residual between the input and its current estimate, without considering their rate.
We propose an adaptive entropy code for the atoms, which in turn enables a rate-aware selection.
From the denoising process, which it shares with the encoder, the decoder predicts which atoms and signs are likely to be chosen.
A binary arithmetic coder then writes the likely choices with fewer bits.
Since every atom now has its own rate, the encoder can take it into account in the selection.
As in rate--distortion optimization, a Lagrangian criterion trades the alignment of each atom with the residual against its rate.
The method requires no training, no extra network evaluation, and no change to the generative model.
On UVG and MCL-JCV, it saves 18\% and 17\% in BD-rate (PSNR) and 22\% and 19\% (LPIPS) over GVCC with the lexicographic code, and 48--51\% over plain GVCC.%
\end{abstract}
\section{Introduction}\label{sec:intro}

Video compression at low bitrates is a natural application of recent advances in video generative models~\cite{ho2022video,wan2025,mao2026gnvcvd,wang2026disco}.
At such bitrates, conventional and learned codecs optimized for a rate--distortion cost tend to lose fine details and produce blurry or blocky reconstructions~\cite{mentzer2022neural,mao2026gnvcvd,wang2026disco}, consistent with the trade-off between distortion and perceptual quality~\cite{blau2018perception,blau2019rethinking}.
Generative codecs overcome this limitation with a learned prior, which fills in plausible details that the transmitted representation does not contain~\cite{qi2025generative}.

Diffusion models are particularly suited to this task, as they generate realistic and diverse videos~\cite{wan2025}.
In most diffusion-based codecs, the encoder transmits a highly compressed representation of the input, which conditions the diffusion decoder and guides the reconstruction of the missing details.
The decoder is either a dedicated conditional model trained for compression or a pretrained model adapted to compression~\cite{yang2023lossy,careil2024towards,mao2026gnvcvd,wang2026disco}.
This yields high perceptual quality at very low bitrates, but each model must first be trained or fine-tuned for compression.

\begin{figure}[t]
\centering
\includegraphics[width=0.85\columnwidth]{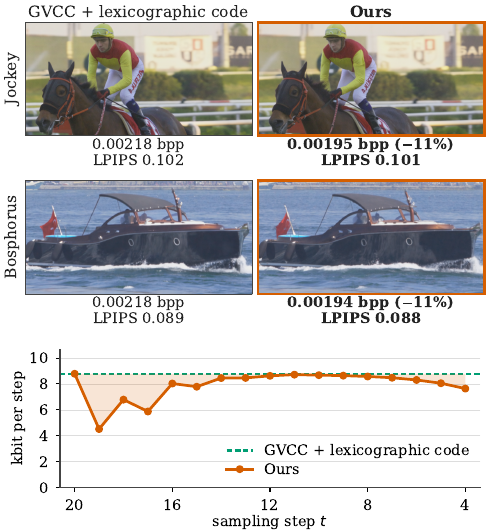}
\caption{UVG at 1080p, with the same number of atoms per cell ($M{=}100$).
On Jockey and Bosphorus, we spend 11\% fewer bits than GVCC with the lexicographic code, with equal or slightly lower LPIPS; 10\% on average over UVG.
Bottom: bits per sampling step, mean over UVG; shaded: bits saved.}
\label{fig:teaser}
\end{figure}

A more recent line of research avoids this training altogether: zero-shot codecs turn a pretrained diffusion model into a codec without modifying it~\cite{ohayon2025compressed,vaisman2026turbo,ronai2026hddcm,zeng2026gvcc}.
The transmitted information only guides the sampling of the pretrained model toward the input, so the central challenge is to describe this guidance as compactly as possible.
Codebook-based methods, starting with DDCM~\cite{ohayon2025compressed}, build the noise that the decoder injects at each denoising step from \emph{atoms}, Gaussian noise vectors of a codebook shared by encoder and decoder, so that only the indices and signs of the selected atoms have to be transmitted for each step.
Turbo-DDCM~\cite{vaisman2026turbo} combines several atoms at each step to make this efficient, and GVCC~\cite{zeng2026gvcc} extends the mechanism to video with the Wan model~\cite{wan2025}.

These codecs typically write the selected atoms with fixed-length codes.
GVCC~\cite{zeng2026gvcc} spends the same number of bits on every signed atom, and Turbo-DDCM~\cite{vaisman2026turbo} uses a more compact lexicographic code for the set of atoms, which still has the same length for every set of $M$ atoms.
With a fixed atom budget, every denoising step thus has the same rate, regardless of the video content and of the position of the step along the sampling trajectory (\cref{fig:teaser}).
Since choosing one atom instead of another does not change the rate, the encoder selects the atoms only by how well they steer the reconstruction toward the input.

In this work, we address these limitations of codebook-based diffusion video codecs by introducing %
\textbf{PACE}, a \textbf{P}robabilistic \textbf{A}tom \textbf{C}oding and \textbf{E}ntropy-aware selection strategy for zero-shot codebook-based video compression models.
From the sampling trajectory shared by the encoder and decoder, we estimate the probability that each atom is selected and the probability of its sign.
A binary arithmetic coder uses these probabilities to assign shorter codes to the choices the decoder expects.
Crucially, these same probabilities give the encoder the rate of each atom, which makes the selection rate-aware: the encoder balances how well the atoms steer the reconstruction against their rate.
The resulting representation adapts to both the content complexity of the video and the denoising step.
We summarize the main contributions of this work as follows.
\begin{itemize}
\item We introduce an adaptive entropy model that predicts from the sampling trajectory how likely each atom and its sign are, assigning shorter representations to more likely choices (\cref{sec:code,sec:bitstream}).
\item We cast atom selection as a Lagrangian problem that trades the alignment of each atom with the residual against its rate, and is solved by keeping the $M$ atoms with the lowest per-atom cost (\cref{sec:selection}).
\item We integrate our approach into GVCC and report extensive video compression results on UVG and MCL-JCV. Our method saves 17--22\% in BD-rate (PSNR and LPIPS) over GVCC with the lexicographic code and 48--51\% over the original GVCC, with negligible computational overhead (\cref{sec:experiments}).
\end{itemize}

\section{Related work}\label{sec:related}

\textbf{Learned and generative video compression.}
Learned video codecs, such as DCVC-FM~\cite{li2024dcvcfm} and DCVC-RT~\cite{jia2025dcvcrt}, are trained end to end for rate and distortion.
Their entropy models predict the probability of each coded symbol with trained networks~\cite{balle2018hyperprior,minnen2018joint}; our probabilities instead come in closed form from the Gaussian codebook, without training.
Generative codecs instead let the decoder synthesize content that the bitstream does not describe.
They rely on adversarial training~\cite{mentzer2022neural}, on the latent space of a generative VQ-VAE~\cite{qi2025generative}, or on a pretrained video diffusion model adapted to the compression task~\cite{mao2026gnvcvd,wang2026disco}.
All of them require compression-specific training or fine-tuning.
\\
\textbf{Zero-shot diffusion compression.}
Zero-shot codecs use a pretrained diffusion model as it is.
DiffC~\cite{theis2022lossy} communicates noisy versions of the signal with reverse channel coding,
first fully implemented by Vonderfecht and Liu
~\cite{vonderfecht2025lossy}.
Free-GVC~\cite{ling2026freegvc} applies reverse channel coding to video and entropy-codes the transmitted seeds.
DDCM~\cite{ohayon2025compressed} instead replaces the noise of each denoising step with atoms of a reproducible Gaussian codebook and transmits their indices.
Turbo-DDCM~\cite{vaisman2026turbo} writes a set of many atoms with a lexicographic code.
For video, GVCC~\cite{zeng2026gvcc} makes the sampler of Wan~\cite{wan2025} stochastic, so that atoms can be injected at every step, and GVCCTurbo~\cite{zeng2026gvccturbo} reduces the number of denoiser evaluations at the decoder.
ZeroGVC~\cite{gao2026zerogvc} uses codebook atoms for the P-frames of an autoregressive video model.
H-DDCM~\cite{ronai2026hddcm} replaces the Gaussian codebooks with randomized Hadamard dictionaries, which need less memory and computation, and writes the set of atoms with a lexicographic code.

These works change how the trajectory is steered, conditioned or accelerated, but not how the atoms are written.
GVCC and GVCCTurbo spend a fixed-length index on every atom, Turbo-DDCM and H-DDCM a fixed-length rank on every set, and ZeroGVC describes no entropy coder for its indices.
To our knowledge, none of them predicts which atoms will be selected.
Our work is complementary: it keeps the generative model, the sampler and the codebooks of GVCC, and changes how the atoms are selected and written.
In exchange, it gives up the robustness to bit flips shown for zero-shot codecs of this kind~\cite{vaisman2026robust}.
\\
\textbf{Rate--distortion optimized coding.}
Weighing distortion against rate with a Lagrange multiplier is the standard way for a video encoder to choose between coding options~\cite{sullivan1998rate,ortega1998rate}.
Our selection applies this principle to the atoms of a cell (\cref{sec:selection}).
Matching-pursuit video coders are the closest classical relative.
They approximate the motion-compensated residual with atoms of an overcomplete dictionary, chosen by their inner product with the residual~\cite{neff1997very}, and code the positions of these atoms~\cite{garrigues2005atom}.
Their dictionaries, however, are fixed sets of structured functions, such as separable Gabor functions~\cite{neff1997very}.
Our atoms are independent Gaussian vectors, drawn anew for every cell, so an atom has no probability of its own: we derive it from the sampling trajectory.
\section{Background}\label{sec:preliminaries}

\textbf{Generative sampling.}
Let $x_0$ be the latent of the video to be compressed.
At each timestep $t=T,\dots,1$, the denoiser of a pretrained diffusion model maps the current latent $x_t$ to an estimate $\hat{x}_{0|t}$ of $x_0$, and the sampler draws
\begin{equation}\label{eq:step}
    x_{t-1}=\mu_t\bigl(x_t,\hat{x}_{0|t}\bigr)+g_t z_t,
    \qquad
    z_t\sim\mathcal{N}(0,I),
\end{equation}
where $\mu_t$ is the mean prescribed by the sampler, and $g_t$ is the noise scale, which is zero for deterministic steps. %
The encoder and the decoder use the same denoiser, sampling schedule, and initial latent $x_T$; therefore, at each step the decoder can compute the same $x_{t-1}$ with \cref{eq:step}, provided that the content-specific noise $z_t$ is encoded into the compressed bitstream.
\\
\textbf{Noise selection from a shared codebook.}
Codebook-based methods~\cite{ohayon2025compressed,vaisman2026turbo,ronai2026hddcm} represent $z_t$ with a small number of indices and signs, which lets the decoder reproduce the sampling trajectory of the encoder.
DDCM~\cite{ohayon2025compressed} replaces $z_t$ in \cref{eq:step} with an atom selected from a codebook of $K$ Gaussian vectors $z_k\sim\mathcal{N}(0,I)$, generated from a seed shared by encoder and decoder.
To determine which atoms steer the trajectory toward $x_0$, the encoder computes the denoising residual $r_t=x_0-\hat{x}_{0|t}$, %
and the alignment $\alpha_k=\langle z_k,r_t\rangle$ of every atom with it; a large $|\alpha_k|$ means that the atom is strongly aligned with $r_t$ and steers the trajectory toward $x_0$. %
Since a single atom approximates the residual only coarsely, Turbo-DDCM~\cite{vaisman2026turbo} combines the $M$ atoms with the largest $|\alpha_k|$, whose indices we denote by $\mathcal S(M)$, using the signs of the inner products as binary coefficients and normalizing the result to unit variance:
\begin{equation}\label{eq:zstar}
    z^\star(M)=\frac{w}{\operatorname{std}(w)},
    \qquad
    w=\sum_{k\in\mathcal S(M)}\operatorname{sign}(\alpha_k)\,z_k.
\end{equation}
The vector $z^\star(M)$ replaces $z_t$ in \cref{eq:step}.
Increasing $M$ generally improves its alignment with the residual, but also requires communicating more indices and signs.
\\
\textbf{Fixed-length codes.}
The simplest representation, used by GVCC~\cite{zeng2026gvcc}, writes every selected atom independently, with $\lceil\log_2 K\rceil$ bits for its index and one bit for its sign, \ie, $M(\lceil\log_2 K\rceil+1)$ bits per step (\emph{index code}).
Since only the indices and signs of the atoms determine $z^\star(M)$, not their order, Turbo-DDCM~\cite{vaisman2026turbo} reduces the representation cost using the lexicographic index of $\mathcal S(M)$ among the $\binom{K}{M}$ possible subsets (followed by one sign bit per selected atom).
This \emph{lexicographic code} requires
\begin{equation}\label{eq:rate}
    R(M)=\left\lceil\log_2\binom{K}{M}\right\rceil+M\quad\text{bits}.
\end{equation}
Given $K$ and $M$, both codes have a fixed length, whatever atoms and signs are selected. %
\\
\textbf{Extension to video.}
GVCC~\cite{zeng2026gvcc} applies the above codebook construction to the Wan video model~\cite{wan2025}, which jointly denoises all latent frames of a group of pictures (GOP). Atom selection, however, is performed separately for each latent frame and denoising step. We refer to each timestep--frame pair as a \emph{cell}. Each cell has its own reproducible codebook, residual, and set of $M$ selected atoms. 
Our probability model, rate-aware selection, and entropy coding all operate at this level. For this reason, in the following we describe a generic cell using the notation introduced above. In particular, $x_t$ denotes the portion of the video latent corresponding to an arbitrary latent frame at timestep $t$. We omit the frame index $f$ because GVCC applies the same cell-wise operations to all latent frames in parallel.

\section{Method}

The index and lexicographic codes of \cref{sec:preliminaries} spend the same number of bits regardless of which atoms are selected and which signs they receive. With PACE, we address this limitation by making both atom coding and selection adaptive to the sampling trajectory. For each cell, we predict the probability of selecting every atom and its sign, allowing likely choices to be represented with fewer bits. The same probabilities provide an estimate of each atom's rate, which the encoder considers during selection. In \cref{sec:code}, we derive the probability model from the sampling trajectory. In \cref{sec:selection}, we use the corresponding coding rate to formulate a rate-aware atom selection. Finally, \cref{sec:bitstream} describes how the selected atoms and their signs are written and recovered.

\begin{figure*}[t]
\centering
\includegraphics[width=\textwidth]{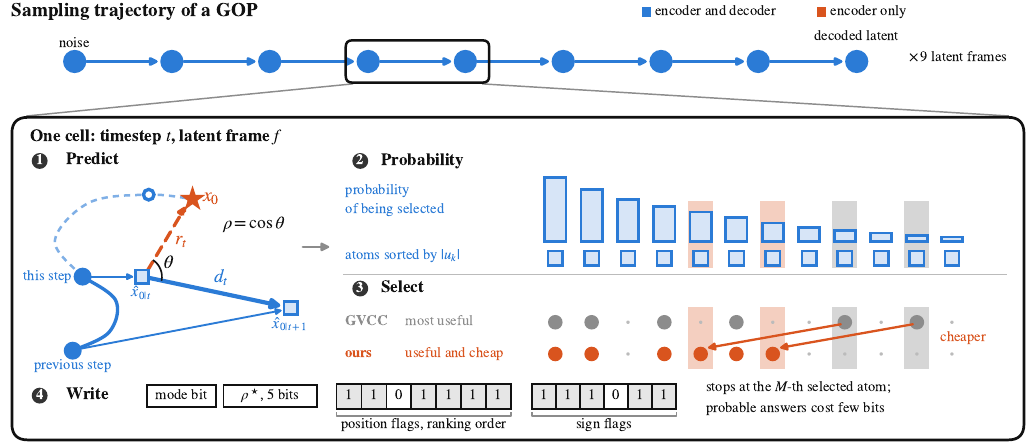}
\caption{Our coding of one cell (schematic; sizes are illustrative).
\ding{182}~The decoder predicts the residual $r_t$ with $d_t$, the difference between the previous and the current estimate; $\rho=\cos\theta$ measures their correlation.
\ding{183}~Atoms are ranked by $|u_k|$, their similarity with $d_t$, and each gets a probability $q_k$ of being selected.
\ding{184}~The encoder, which knows $r_t$, swaps some atoms that GVCC would select (largest similarity $|v_k|$ with $r_t$) for cheaper ones with almost the same $|v_k|$.
\ding{185}~A BAC writes the cell (position flag $1$: selected; sign flag $1$: predicted sign).}
\label{fig:overview}
\end{figure*}

\subsection{Adaptive probability model}
\label{sec:code}

\textbf{Probabilities required by the coder.}
We use a binary arithmetic coder (BAC)~\cite{witten1987arithmetic,martin1979range}, which assigns approximately $-\log_2 p$ bits to a binary outcome of probability $p$. Coding a cell involves two types of binary decisions for each atom $k$: whether the atom is selected and, if so, whether its sign matches the one predicted by the decoder. We denote the probability of the first event by $q_k$ and that of the second by $\pi_k$. Since arithmetic coding requires the encoder and decoder to use identical probabilities, $q_k$ and $\pi_k$ must be computed from information available to both.

In the following, we show how to derive these estimates from the sampling trajectory.
\\
\textbf{A shared residual prediction.}
The encoder selects atoms according to the residual $r_t=x_0-\hat{x}_{0|t}$, which the decoder cannot compute because it does not know $x_0$. Both sides, however, observe the sequence of denoiser estimates produced along the sampling trajectory. Let $\hat{x}_{0|t+1}$ denote the estimate from the preceding step. We use its difference from the current estimate as a shared proxy for the residual:
\begin{equation}\label{eq:d}
    d_t=\hat{x}_{0|t+1}-\hat{x}_{0|t},
\end{equation}
Notably, this quantity is exactly the change in the residual between the two steps:
\begin{equation}
    d_t
    =
    \left(x_0-\hat{x}_{0|t}\right)
    -
    \left(x_0-\hat{x}_{0|t+1}\right)
    =
    r_t-r_{t+1}.
\end{equation}
Thus, although $d_t$ does not reveal $r_t$, it carries information about its direction. In practice, the two vectors are positively correlated throughout the sampling trajectory, particularly in the early steps (\cref{fig:steps}). In the final steps, consecutive estimates differ only slightly, and an average of earlier estimates provides a more informative reference than the immediately preceding one. At the first coded step, where no earlier estimate is available, we use the lexicographic code of \cref{eq:rate}.
\\
\textbf{A Gaussian relation between the two scores.}
For every atom $z_k$, we compute its normalized similarity with the prediction $d_t$, and with the residual $r_t$, which only the encoder knows, obtaining:
\begin{equation}\label{eq:uv}
    u_k
    =
    \frac{\langle z_k,d_t\rangle}{\|d_t\|},
    \qquad
    v_k
    =
    \frac{\langle z_k,r_t\rangle}{\|r_t\|}.
\end{equation}
Since $v_k=\alpha_k/\|r_t\|$, the usual selection of
\cref{sec:preliminaries} keeps the $M$ atoms with the largest
$|v_k|$ and assigns each selected atom the sign of $v_k$.

The atoms of the current cell are independent standard Gaussian
vectors, drawn independently of $d_t$ and $r_t$.
Therefore, $u_k$ and $v_k$ are jointly standard normal, with
correlation
\begin{equation}\label{eq:rho}
    \rho
    =
    \frac{\langle d_t,r_t\rangle}
         {\|d_t\|\,\|r_t\|}.
\end{equation}
This correlation is the cosine of the angle $\theta$ between $d_t$ and $r_t$, as illustrated in block~1 of \cref{fig:overview}.
For jointly standard normal variables, this correlation completely
determines the conditional distribution:
\begin{equation}\label{eq:regression}
    v_k\mid u_k\sim\mathcal N\bigl(\rho u_k,\,1-\rho^2\bigr).
\end{equation}
Eq. ~\eqref{eq:regression} provides the connection required by the
probability model.
The decoder observes $u_k$, while the conditional Gaussian describes
the possible values of the encoder-only score $v_k$.
When $\rho=0$, $u_k$ provides no information about $v_k$; as $\rho$
approaches one, $v_k$ becomes increasingly concentrated around $u_k$.
The derivation is given in the supplementary material.
Only the encoder can compute $\rho$ from \cref{eq:rho}; therefore, this value must be encoded into the bitstream for the decoder as described in
\cref{sec:bitstream}.
\\
\textbf{From scores to probabilities.}
Now we can use the conditional distribution of $v_k$ to derive
the two probabilities required by the BAC.
The exact event that an atom belongs to the $M$ largest values of
$|v_k|$ depends jointly on all $K$ scores.
We approximate this operation by selecting an atom whenever
$|v_k|>\tau$.
Since $v_k$ is standard normal, we set

\begin{equation}
    \tau=-\Phi^{-1}\left(\frac{M}{2K} \right),
\end{equation}
where $\Phi$ is the standard normal cumulative distribution function, so that the threshold is crossed with probability $M/K$ and the model selects $M$ atoms on average.

The probability of selecting the $k$-th atom can be computed by both the encoder and the decoder from \cref{eq:regression} as the probability of the two tails $|v_k|>\tau$:
\begin{equation}\label{eq:q}
    q_k
    =
    \Phi\left(
        \frac{\rho |u_k|-\tau}{\sqrt{1-\rho^2}}
    \right)
    +
    \Phi\left(
        \frac{-\rho |u_k|-\tau}{\sqrt{1-\rho^2}}
    \right).
\end{equation}
If the $k$-th atom is selected, the probability that $v_k$ and $u_k$ have the same sign is
\begin{equation}\label{eq:s}
    \pi_k
    =
    \frac{1}{q_k}
    \Phi\left(
        \frac{\rho |u_k|-\tau}{\sqrt{1-\rho^2}}
    \right).
\end{equation}
The BAC uses $\pi_k$ to code whether the sign of a selected atom is the predicted one, the sign of $u_k$.
Once $\rho$ is known, both probabilities can be reproduced by the
decoder.
For $\rho=0$, they reduce to $q_k=M/K$ and $\pi_k=1/2$, recovering the
uniform model implicit in the fixed-length representations.
For every $\rho>0$, both probabilities increase with $|u_k|$ (block~2 of \cref{fig:overview}).

\subsection{Rate-aware atom selection}
\label{sec:selection}

The encoder relies on the probability model of \cref{sec:code} to estimate the rate of each atom.
We now use these rates during selection, so that an atom is evaluated both by how well it approximates the residual and by how many bits it costs.
\\
\textbf{The rate of selecting an atom.}
For atom $k$, the probability of the outcome ``not selected'' is $1-q_k$, and its ideal code length is
$-\log_2(1-q_k)$ bits.
Selecting the atom instead requires the outcome ``selected'', whose code length is $-\log_2 q_k$, followed by its sign.

The probability assigned to the actual sign is
\[
    s_k
    =
    \begin{cases}
        \pi_k,
        & \text{if }
          \operatorname{sign}(v_k)=\operatorname{sign}(u_k),\\[2pt]
        1-\pi_k,
        & \text{otherwise}.
    \end{cases}
\]
Thus, the selected atom and its sign require
$-\log_2 q_k-\log_2 s_k$ bits.
We define the rate of selecting atom $k$ as the increase in ideal code length relative to leaving it out:
\begin{equation}\label{eq:cost}
\begin{aligned}
    \Delta R_k
    &=
    \underbrace{
        -\log_2 q_k-\log_2 s_k
    }_{\text{selected}}
    -
    \underbrace{
        \bigl[-\log_2(1-q_k)\bigr]
    }_{\text{not selected}}\\
    &=
    \log_2\frac{1-q_k}{q_k}
    -
    \log_2 s_k.
\end{aligned}
\end{equation}
An atom that the decoder expects to be selected and whose sign it
predicts correctly has a small rate.
Only the encoder can compute $s_k$ and hence $\Delta R_k$, because it knows
the actual sign of $v_k$. 
For selection, the encoder evaluates $q_k$ and $\pi_k$ using the correlation $\rho$ from \cref{eq:rho}, quantized on the $5$-bit grid and denoted by $\rho^\star$.%
\\
\textbf{The selection.}
We recast the problem of selecting the set of atoms $S^\star$ that minimize the residual distance in the latent space under a rate constraint as the Lagrangian optimization problem 
\begin{equation}\label{eq:score}
    \mathcal S^\star=\operatorname*{arg\,min}_{\mathcal S:\,|\mathcal S|=M}\ \sum_{k\in\mathcal S}\bigl(\lambda\,\Delta R_k-|v_k|\bigr),
\end{equation}
where $|v_k|$ measures the reduction in residual distance in the latent space when the $k$-th atom is selected (i.e., how much it contributes steering the trajectory towards $x_0$) and $\Delta R_k$ is the rate corresponding to the $k$-th atom when encoded according to the scheme in the following section.
It can be shown that the above optimization problem can be solved at the encoder side simply selecting the $M$ atoms with the smallest $\lambda\,\Delta R_k-|v_k|$ cost term.
For $\lambda>0$, an atom that is slightly less aligned with the residual can still be selected thanks to its rate advantage (block~3 of \cref{fig:overview}). %
Clearly, when $\lambda = 0$ (or when $\rho^\star = 0$) \cref{eq:score} falls back to the baseline selection (\textit{i.e.,} considering only $|v_k|$).

Importantly, $\lambda$ is not used to control the operating rate.
The encoder always selects exactly $M$ atoms per cell, and different
rate points are obtained by varying $M$, which also determines the
threshold $\tau$ in \cref{sec:code}.
The parameter $\lambda$ only sets the local trade-off between
alignment and rate for a given $M$.
We use one fixed value of $\lambda$ for every sequence and operating
point, as specified in \cref{sec:experiments}.

The decoder does not evaluate \cref{eq:score} and does not need to know
$\lambda$.
It only recovers the selected atoms and their signs from the
bitstream, as described in \cref{sec:bitstream}.
After the selection, $q_k$ and $\pi_k$ are only approximate, since the model of \cref{sec:code} describes the usual selection; the code remains decodable because encoder and decoder use the same probabilities.

\begin{figure*}[t]
\centering
\includegraphics[width=\textwidth]{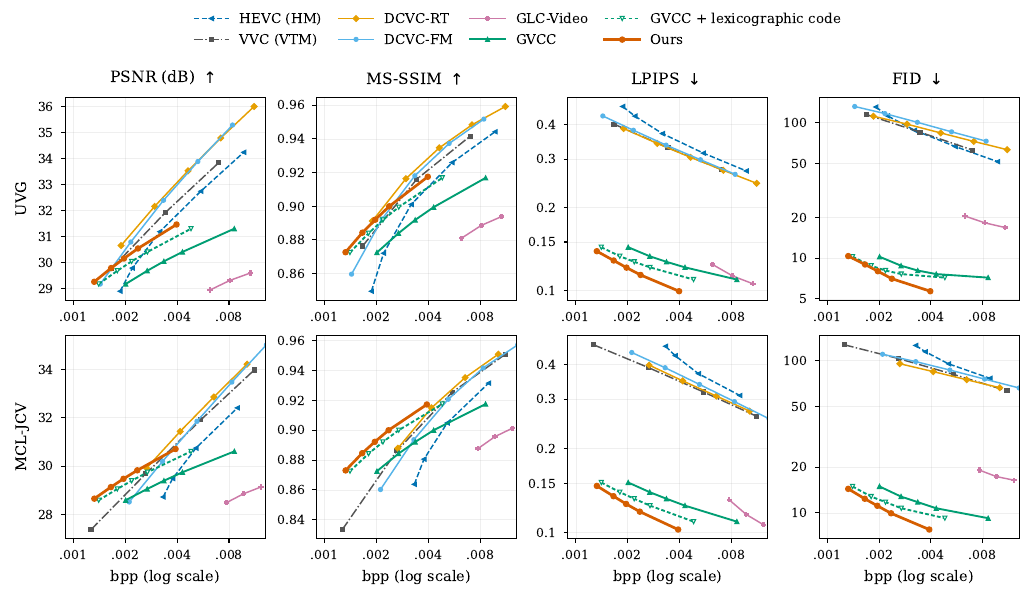}
\caption{Rate--quality curves at 1080p on UVG (top) and MCL-JCV (bottom).
Generative codecs (GVCC, ours, GLC-Video) are far better than classical and neural codecs in LPIPS and FID.
In PSNR and MS-SSIM, DCVC-RT leads on UVG, and our method is above VVC at low rates on both datasets.
Among the generative codecs, our curve is the leftmost at every quality: at the same rate it improves PSNR, MS-SSIM, LPIPS and FID over the lexicographic code.
Rate, LPIPS and FID on log axes.}
\label{fig:rd}
\end{figure*}

\subsection{Efficient cell entropy coding}\label{sec:bitstream}
This section describes a scheme for efficiently entropy-coding the selected atoms and signs of a cell.
A cell is written and read as four fields (block~4 of \cref{fig:overview}): a mode bit, the correlation $\rho^\star$, the position flags, and the sign flags.
Since $q_k$ models the binary event that atom $k$ is selected, the BAC processes the atoms and writes one position flag per atom, in a shared order, up to the last selected one.
The mode bit tells whether the cell uses the code described in this section, which we call the \textit{entropy code}, or the lexicographic code of \cref{eq:rate}.
The encoder writes the shorter of the two, so a cell never costs more than one bit over the lexicographic code, which is used in particular at the first coded step, where no residual prediction is available.
When entropy coded, the next $5$ bits carry the quantized correlation $\rho^\star$ (details in the supplementary), from which both sides compute $q_k$ and $\pi_k$.

The encoder and decoder generate the same $K$ atoms, compute their scores $u_k$ using \cref{eq:uv}, and sort them in decreasing order of $|u_k|$.
Since $q_k$ grows with $|u_k|$ (\cref{sec:code}), this order goes from the atom most likely to be selected to the least likely. %
Let $k_1,\dots,k_K$ denote the atom indices in this shared order.
The BAC visits the atoms in this order and writes for each one a position flag, $1$ if the atom is selected and $0$ otherwise, with probability $q_{k_i}$ and $1-q_{k_i}$, respectively.
The encoder stops after the $M$-th flag equal to $1$; the decoder counts the selected atoms and stops at the same position. %

After identifying the $M$ selected atoms, the encoder writes their sign flags in the same shared order.
For each selected atom $k$, the flag equals one when
$\operatorname{sign}(v_k)=\operatorname{sign}(u_k)$ and zero otherwise.
The two outcomes are encoded with probabilities $\pi_k$ and $1-\pi_k$, respectively.

A cell therefore costs the $6$ bits of the mode and $\rho^\star$, plus $-\log_2$ of the probability of each flag written; the BAC adds a small overhead, and all rates in \cref{sec:experiments} are measured on the real files.
The decoder reads the fields in the same order, recovers the $M$ selected atoms and their signs, and builds $z^\star(M)$ with \cref{eq:zstar}, using $\mathcal S^\star$ in place of $\mathcal S(M)$.
Neither $\lambda$ nor the rates $\Delta R_k$ used during selection are transmitted.

\section{Experiments}\label{sec:experiments}

\begin{table}[t]
\centering
\footnotesize
\setlength{\tabcolsep}{4pt}
\begin{tabular*}{\columnwidth}{@{\extracolsep{\fill}}lcccc@{}}
\toprule
& \multicolumn{2}{c}{vs GVCC + lexicographic code} & \multicolumn{2}{c}{vs GVCC} \\
\cmidrule(lr){2-3}\cmidrule(l){4-5}
BD-rate, \% & UVG & MCL-JCV & UVG & MCL-JCV \\
\midrule
PSNR    & $-17.7$ & $-17.0$ & $-48.1$ & $-47.6$ \\
MS-SSIM & $-13.4$ & $-12.2$ & $-44.9$ & $-44.0$ \\
LPIPS   & $-22.4$ & $-19.2$ & $-50.6$ & $-48.5$ \\
FID     & $-11.9$ & $-20.5$ & $-41.9$ & $-48.8$ \\
\bottomrule
\end{tabular*}
\caption{BD-rate (negative values mean fewer bits for same quality) of our method against GVCC with the lexicographic code and against plain GVCC.
PSNR, MS-SSIM and LPIPS: mean of the per-sequence BD-rates; FID: one curve per dataset.}
\label{tab:bd}
\end{table}

\begin{table*}[t]
\centering
\footnotesize
\begin{tabular*}{\textwidth}{
    @{\extracolsep{\fill}}llccccccc@{}
}
\toprule
& \multicolumn{2}{c}{Components}
& \multicolumn{2}{c}{UVG 1080p}
& \multicolumn{2}{c}{MCL-JCV 1080p}
& \multicolumn{2}{c}{UVG 720p} \\
\cmidrule(lr){2-3}
\cmidrule(lr){4-5}
\cmidrule(lr){6-7}
\cmidrule(l){8-9}
Method
& Atom coding
& Rate-aware selection
& PSNR & LPIPS
& PSNR & LPIPS
& PSNR & LPIPS \\
\midrule
GVCC
& Index
& $\times$
& \multicolumn{6}{c}{reference} \\

GVCC + lexicographic code
& Lexicographic
& $\times$
& $-36.6$ & $-35.8$
& $-36.7$ & $-36.0$
& $-37.0$ & $-35.9$ \\

Ours without selection
& Entropy coded
& $\times$
& $-38.2$ & $-37.2$
& $-38.4$ & $-37.5$
& $-40.7$ & $-39.3$ \\

Ours
& Entropy coded
& $\checkmark$
& $-48.1$ & $-50.6$
& $-47.6$ & $-48.5$
& $-54.7$ & $-61.8$ \\
\bottomrule
\end{tabular*}
\caption{
Ablation of the atom coding scheme and rate-aware selection.
We report BD-rate (\%) relative to GVCC; negative values indicate rate
savings at equal quality.
The lexicographic code is from Turbo-DDCM~\cite{vaisman2026turbo},
whereas the entropy code and rate-aware selection are ours.
}
\label{tab:ablation}
\end{table*}

\subsection{Experimental setup}\label{sec:setup}
\textbf{Implementation.}
We build PACE on the text-to-video variant of GVCC~\cite{zeng2026gvcc} (GVCC-T2V), since this variant uses only codebook atoms for compression. %
Throughout this section, ``GVCC'' refers to GVCC-T2V.
We use the public GVCC implementation with its original Wan~2.1-14B
backbone~\cite{wan2025} and configuration: $K=16{,}384$ atoms,
$20$ sampling steps, the last three of which are deterministic, and
we fix the seed to $42$.
With $T=20$, the coded steps are $t=20,\dots,4$.
At $t=20$, no earlier denoiser estimate is available, so the cell is encoded with the lexicographic code.
We obtain five operating points by varying the number of atoms per
cell over $M\in\{60,80,100,128,256\}$.
The parameter $\lambda$ is fixed to $0.4$ for every sequence and
operating point.
To compute the prediction $d_t$ in \cref{eq:d}, we use the preceding estimate $\hat{x}_{0|t+1}$ down to $t=12$ and, from $t=11$ on, the mean of $\hat{x}_{0|13},\dots,\hat{x}_{0|t+1}$.
This reference schedule and $\lambda$ were selected once on the JVET
test sequences~\cite{jvet-aj2016} before evaluation.
Neither UVG~\cite{mercat2020uvg} nor MCL-JCV~\cite{wang2016mcljcv} was used to tune any component of the method.
\\
\textbf{Datasets and metrics.}
We evaluate on UVG~\cite{mercat2020uvg} (7 sequences) and MCL-JCV~\cite{wang2016mcljcv} (30 sequences) at
$1920\times1080$, using complete sequences divided into $33$-frame GOPs.
This yields $117$ GOPs for UVG and $106$ for MCL-JCV.
PSNR, MS-SSIM, and LPIPS (AlexNet)~\cite{zhang2018lpips} are computed on RGB frames and averaged first over frames and then over sequences.
FID~\cite{heusel2017fid} is computed on $28$ patches of $256\times256$ pixels from every fourth frame, pooled over each
dataset.
Rates are measured in bits per pixel from the resulting bitstreams, and BD-rates~\cite{bjontegaard2001} are computed per sequence and averaged.
Results at 720p are reported in the supplementary material.
\\
\textbf{Baselines.}
We compare against HEVC (HM-16.25) and VVC (VTM-17.0) in their low-delay configurations, DCVC-RT~\cite{jia2025dcvcrt}, and DCVC-FM~\cite{li2024dcvcfm}, all with an intra frame every 32 frames, as well as GLC-Video~\cite{qi2025generative} with its default settings.
All methods are evaluated on the same frames using their public code and pretrained weights.
Our direct generative baseline is GVCC, evaluated using its public implementation.
GVCC represents each signed atom with 15 bits: 14 for its index and one for its sign.
We additionally implement the lexicographic code of Turbo-DDCM~\cite{vaisman2026turbo} within GVCC, providing a stronger non-adaptive coding baseline.
This comparison separates the gain obtained from a more compact representation of the same atoms from that introduced by our adaptive probability model and rate-aware selection.
We do not compare with the other zero-shot codebook video codecs, ZeroGVC~\cite{gao2026zerogvc}, H-DDCM~\cite{ronai2026hddcm} and GVCCTurbo~\cite{zeng2026gvccturbo}, since, to our knowledge, their code is not publicly available.

\subsection{Main results}\label{sec:results}
\textbf{Comparison with GVCC.} 
As shown in \cref{fig:rd}, our method consistently shifts GVCC's RD curves towards lower rates, across all metrics and on both datasets, with BD-rate savings of up to $30.4\%$ in PSNR (on \emph{Beauty}) over GVCC with the lexicographic code.
The average BD-rates in \cref{tab:bd} confirm that these gains remain strong even when our method is compared against the more competitive baseline of GVCC with the lexicographic code.
Since this baseline selects exactly the same atoms as GVCC, the additional savings highlight the contribution of our adaptive probability model and rate-aware atom selection.
The gains are especially pronounced at higher rates and increase further at 720p. Their dependence on the atom budget and spatial resolution is analyzed in the supplementary material.
At the same rate, our temporal consistency is comparable to that of GVCC with the lexicographic code (supplementary).
Since the prediction reuses the denoiser estimates that the sampler already computes, these savings need no extra network evaluation: encoding takes as long as with GVCC and decoding $1.5\%$ longer, with the same peak GPU memory (\cref{tab:complexity}). %
\\
\textbf{Comparison with other codecs.} 
At these low rates, generative codecs clearly outperform conventional and neural codecs in LPIPS and FID. In PSNR and MS-SSIM, DCVC-RT remains the best on UVG, as expected, but our method surpasses VVC at low rates on both datasets and, on MCL-JCV, in MS-SSIM at every rate.

\begin{table}[t]
\centering
\footnotesize
\setlength{\tabcolsep}{4pt}
\begin{tabular*}{\columnwidth}{@{\extracolsep{\fill}}lccc@{}}
\toprule
 & encoder time & decoder time & peak GPU memory \\
\midrule
Ours vs.\ GVCC & $0.0 \pm 0.2\%$ & $+1.5 \pm 0.9\%$ & $0.0\%$ \\
\bottomrule
\end{tabular*}
\caption{Cost of our method relative to the public implementation of GVCC, per GOP at 1080p ($M=80$, same NVIDIA A40): mean $\pm$ standard deviation of the paired differences over three UVG sequences (HoneyBee, Beauty and Jockey; one GOP each, two runs.).}

\label{tab:complexity}
\end{table}

\subsection{Further analysis}\label{sec:analysis}
\begin{figure}[t]
\centering
\includegraphics[width=\columnwidth]{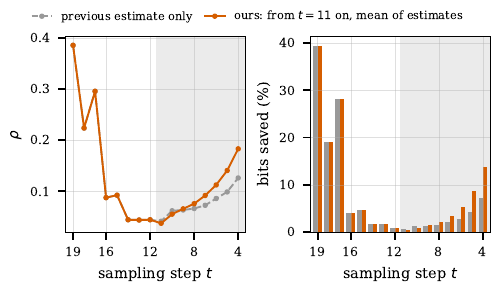}
\caption{Along the sampling trajectory, with our reference and with the previous estimate alone (UVG, 1080p, $M=80$, GOPs 1--3, $\lambda=0.4$).
Left: correlation $\rho$ between the predicted and the true inner products of the atoms.
Right: bits saved at each step over the lexicographic code, as a share of its bits.
Shaded: the steps where our reference averages the earlier estimates; before, the two references coincide.}
\label{fig:steps}
\end{figure}

\textbf{Where the gain comes from.}
All BD-rates in \cref{tab:ablation} are measured relative to GVCC.
Replacing its index code with the lexicographic code already saves about $37\%$ of the rate.
When coding the same atoms, our entropy code provides a smaller additional gain, whereas enabling rate-aware selection yields the largest improvement, bringing the total savings to $48$--$62\%$.
This shows that the predicted probabilities are most effective when they also guide selection, including atoms that preserve the residual alignment while being less expensive to encode.
The same trend holds for the smaller Wan~2.1-1.3B model (supplementary material).
\\
\textbf{Choice of $\lambda$.}
\Cref{tab:lambda} measures the trade-off set by $\lambda$ in \cref{eq:score} on MCL-JCV, which, unlike the JVET sequences, was not used to choose $\lambda$.
As $\lambda$ grows, the bitstream at the same $M$ becomes shorter, from $1.3\%$ to $17.3\%$ fewer bits than GVCC with the lexicographic code.
The gain in quality at the same rate, instead, grows up to $\lambda=0.4$--$0.6$ and shrinks at $\lambda=1$.
A small $\lambda$ loses little alignment: many atoms around the $M$-th largest $|v_k|$ have almost the same $|v_k|$, so the encoder can swap a selected atom for one with a lower rate at almost no loss.
A large $\lambda$ also discards atoms with a large $|v_k|$, and the saved bits no longer compensate for the lost alignment.
The value we use, $\lambda=0.4$, is within $0.02$\,dB of the best PSNR and gives the best LPIPS.
\\
\textbf{The prediction along the sampling trajectory.} 
\Cref{fig:steps} shows, at each sampling step $t$, the correlation $\rho$ between $d_t$ and $r_t$ (left) and the bits saved over the lexicographic code (right), with our reference and with the previous estimate alone.
The two panels confirm the relation expected from \cref{sec:code}: larger values of $\rho$ lead to larger rate savings. The correlation is highest at the beginning of the trajectory, and the first three predicted steps, $t=19$, $18$ and $17$, account for $56\%$ of the savings on UVG and $52\%$ on MCL-JCV.
The gains decrease in the intermediate steps, where the trajectory provides a weaker prediction of the remaining residual.
Toward the end, averaging earlier estimates provides a more informative reference than using only the previous one: at $t=4$, it increases $\rho$ from $0.13$ to $0.18$, and over $t=11,\dots,4$ it yields $1.7\times$ larger savings.
\\
\textbf{Complexity.}\label{sec:complexity} 
Our prediction reuses the estimates $\hat{x}_0$ already produced by the sampler and therefore requires no additional network evaluations.
For each cell, the encoder and decoder perform one additional matrix--vector product to correlate $d_t$ with the $K$ atoms, rank the resulting scores, and run the BAC.
They also store two additional latent tensors per latent frame, while the decoder must generate all $K$ atoms rather than only the selected ones.

\begin{table}[t]
\centering
\footnotesize
\setlength{\tabcolsep}{5pt}
\begin{tabular*}{\columnwidth}{@{\extracolsep{\fill}}lccc@{}}
\toprule
& Bits (\%) & \multicolumn{2}{c}{At the same rate} \\
\cmidrule(l){3-4}
$\lambda$ & at the same $M$ & $\Delta$PSNR (dB) $\uparrow$ & $\Delta$LPIPS $\downarrow$ \\
\midrule
0 & $-1.3$ & $+0.02$ & $-0.0005$ \\
0.2 & $-5.2$ & $+0.19$ & $-0.0048$ \\
0.4 (ours) & $-9.5$ & $+0.25$ & $\mathbf{-0.0054}$ \\
0.6 & $-12.9$ & $\mathbf{+0.27}$ & $-0.0047$ \\
1.0 & $-17.3$ & $+0.16$ & $-0.0002$ \\
\bottomrule
\end{tabular*}
\caption{Effect of $\lambda$ on MCL-JCV (1080p, $M=80$, first two GOPs of 10 sequences), relative to GVCC with the lexicographic code.
Bits: change in bitstream size at the same $M$.
$\Delta$: our quality minus that of the baseline at our rate, interpolated in log-rate between its points at $M=60$ and $M=80$ on the same GOPs.
At $\lambda=0$, the selected atoms are those of GVCC and only the code changes.}
\label{tab:lambda}
\end{table}

As reported in \cref{tab:complexity}, these operations leave the
encoder runtime and peak GPU memory unchanged relative to GVCC, while
increasing decoder runtime by only $1.5\%$.
We also verified bit-exact decoding, with the decoder on a different cluster node than the encoder, for all 153 cells of each of three 1080p GOPs (two from UVG, one from MCL-JCV).

\section{Conclusion and Limitations}\label{sec:conclusion}
We introduced an adaptive entropy model for the atoms of zero-shot codebook codecs. By exploiting the Gaussian codebook and the sampling trajectory shared with the decoder, our model derives a probability for selecting each atom and predicting its sign. These probabilities not only allow likely choices to be entropy-coded with fewer bits, but also provide an explicit coding cost that the encoder incorporates into a rate-aware atom selection. Our method therefore makes both coding and selection adaptive to the video content and denoising step, without training, additional network evaluations, or changes to the underlying generative model. On UVG and MCL-JCV, it saves $17$--$22\%$ in BD-rate over GVCC with the lexicographic code and approximately half the rate of plain GVCC, at almost the same computational cost.

These gains, however, depend on how predictable the sampling trajectory is. As the correlation $\rho$ approaches zero, the probabilities become uniform, the rate-aware criterion approaches the original atom selection, and the entropy coder falls back to the lexicographic code. The method therefore gradually converges toward the baseline when the trajectory provides little useful information. Since this behavior depends on the generative model and sampler, the prediction reference and $\lambda$ may require adaptation when transferring the method to a different architecture. %
Automatically selecting these parameters remains an interesting direction for future work.
\clearpage
\setcounter{section}{0}\setcounter{equation}{0}\setcounter{figure}{0}\setcounter{table}{0}
\renewcommand{\theHsection}{S.\arabic{section}}\renewcommand{\theHequation}{S.\arabic{equation}}
\renewcommand{\theHfigure}{S.\arabic{figure}}\renewcommand{\theHtable}{S.\arabic{table}}
\renewcommand{\topfraction}{0.9}\renewcommand{\dbltopfraction}{0.9}\renewcommand{\bottomfraction}{0.8}
\renewcommand{\textfraction}{0.07}\renewcommand{\floatpagefraction}{0.75}\renewcommand{\dblfloatpagefraction}{0.75}
\setcounter{topnumber}{3}\setcounter{dbltopnumber}{3}\setcounter{bottomnumber}{2}\setcounter{totalnumber}{6}
\maketitlesupplementary

\renewcommand{\thesection}{\Alph{section}}
\renewcommand{\theequation}{S\arabic{equation}}
\renewcommand{\thefigure}{S\arabic{figure}}
\renewcommand{\thetable}{S\arabic{table}}

\noindent This document complements the paper and has two parts. Part~I collects the material that the paper defers to the
supplementary: the implementation and the evaluation protocol, the derivation of the probability model of Eqs.~(8)--(11), the
coding of the correlation and of the mode bit, and the solution of the rate-aware selection of Eq.~(13)
(Secs.~\ref{sec:supp_impl}--\ref{sec:supp_selection}). Part~II reports additional experiments: checks of the probability model, of
the rate and of the quality gain of the selection (Secs.~\ref{sec:supp_calibration}--\ref{sec:supp_control}); an extension of the
evaluation of the paper, with confidence intervals, 720p, the smaller Wan~2.1-1.3B model, the number of atoms and the
resolution, and temporal consistency (Secs.~\ref{sec:supp_ci}--\ref{sec:supp_temporal}); the application of the method to the FLF2V
variant of GVCC and to Turbo-DDCM with FLUX (Secs.~\ref{sec:supp_flf2v} and~\ref{sec:supp_flux}); and a visual comparison of the
three codecs (Sec.~\ref{sec:supp_visual}). Equations, figures and tables of this document carry the prefix S; numbers without
prefix refer to the paper.

GVCC has several variants: the paper and Part~I use the text-to-video one, GVCC-T2V, and FLF2V, which conditions each GOP on its
first and last frame, is the subject of Sec.~\ref{sec:supp_flf2v}. We use the names of Tab.~2 of the paper and, in tables and
figures, the labels (a)--(d): (a)~GVCC, which writes each signed atom with 15~bits; (b)~GVCC + lexicographic code, the same atoms
written with the lexicographic code of Eq.~(3); (c)~Ours without selection, our entropy code with the atoms of GVCC
($\lambda = 0$); (d)~Ours, with the rate-aware selection ($\lambda = 0.4$). Rows (a), (b) and (c) decode the same video. As in
the paper, a negative BD-rate means fewer bits for the same quality.

\supppart{Part I: Technical details and derivations}

\section{Implementation details}
\label{sec:supp_impl}

\subsection{Codec configuration}

\paragraph{Codec.}
We use Wan~2.1-14B~\cite{wan2025} with the public implementation of GVCC-T2V~\cite{zeng2026gvcc}. Each cell has $K = 16{,}384$ atoms.
Of the 20 sampling steps, the 17 stochastic ones carry atoms ($t = 20, \dots, 4$) and the last three are deterministic. We keep
the noise scale of GVCC (\texttt{g\_scale} $= 3$), the empty prompt and the seed 42. A GOP of 33 frames has 9 latent frames, hence
$17 \times 9 = 153$ cells. The reference of the prediction and $\lambda = 0.4$ are those of Sec.~5.1: the previous estimate down
to $t = 12$, the mean of $\hat x_{0|13}, \dots, \hat x_{0|t+1}$ from $t = 11$ on, and the lexicographic code at $t = 20$. The
smaller Wan~2.1-1.3B of Sec.~\ref{sec:supp_13b} uses the same configuration, and the codecs of Secs.~\ref{sec:supp_flf2v}
and~\ref{sec:supp_flux} are configured in their own sections.

\paragraph{Bitstream.}
Each GOP is written to one file with three parts. The first is a 32-bit header. The second is a stream of raw bits, padded to a
byte, which holds for every cell the mode bit, followed by the 5-bit index of $\rho^\star$ for an entropy-coded cell, or by the
rank of the index set and the $M$ sign bits for a cell in the lexicographic code. The third is the stream of the BAC, implemented
as a range coder (the \texttt{constriction} library~\cite{bamler2022constriction}, 32-bit words); for each entropy-coded cell it
holds the position flags, in decreasing order of $|u_k|$ up to the $M$-th selected atom, followed by the $M$ sign flags. The
decoder is a separate program and decodes bit-exactly (Sec.~5.3).

\subsection{Operating points}
Tab.~\ref{tab:supp_points} lists the operating points of every method. The same values are used on UVG~\cite{mercat2020uvg} and MCL-JCV~\cite{wang2016mcljcv}, and for each baseline, we keep only the points available for every sequence.

\begin{table}[t]
  \centering\small
  \begin{adjustbox}{max width=\linewidth}\begin{tabular}{llc}
    \toprule
    Codec & Parameter & Values \\
    \midrule
    GVCC-T2V, Ours (1080p) & $M$ & 60, 80, 100, 128, 256 \\
    GVCC-T2V, Ours (720p) & $M$ & 64, 128, 256 \\
    GVCC, Ours (Wan 2.1-1.3B, 480p) & $M$ & 32, 64, 128, 256 \\
    GVCC-FLF2V, Ours (720p) & $M$ & 64, 128, 256 \\
    Turbo-DDCM, Ours (FLUX.1-dev) & $M$ & 100, 150, 200, 250, 300 \\
    \midrule
    HEVC (HM-16.25) & QP & 32, 36, 40, 44, 48, 51 \\
    VVC (VTM-17.0) & QP & 37, 42, 47, 52, 57 \\
    DCVC-RT & $q$ & 0, 8, 16, 24, 32 \\
    DCVC-FM (1080p) & $q$ & 0, 8, 16, 24, 32 \\
    GLC-Video & $q$ & 0, 16, 32, 48, 63 \\
    \bottomrule
  \end{tabular}\end{adjustbox}
  \caption{Operating points. HEVC, VVC, DCVC-RT and DCVC-FM: an intra frame every 32 frames; GLC-Video: default settings.}
  \label{tab:supp_points}
\end{table}

\subsection{Datasets and metrics}

\paragraph{Datasets.}
UVG~\cite{mercat2020uvg} has 7 sequences of 600 frames (ShakeNDry: 300), and MCL-JCV~\cite{wang2016mcljcv} has 30 sequences of 120,
125 or 150 frames. Each sequence is split into consecutive GOPs of 33 frames, and only complete GOPs are coded: 117 GOPs on UVG
and 106 on MCL-JCV, which cover 99\% and 85\% of the frames. All methods, baselines included, are evaluated on the same frames.
In the following, whole sequences means all their complete GOPs. At 720p and 480p, we downscale the 1080p frames of UVG to $1280 \times 720$ and $848 \times 480$ with a Lanczos filter.

\paragraph{Metrics.}
PSNR is computed on 8-bit RGB, MS-SSIM~\cite{wang2003msssim} with \texttt{pytorch\_msssim} on RGB in $[0, 1]$, and
LPIPS~\cite{zhang2018lpips} with AlexNet (v0.1). The three are averaged over the frames, then over the sequences.
FID~\cite{heusel2017fid} is computed as in Sec.~5.1, with one curve per dataset. DISTS~\cite{ding2022dists} is computed with \texttt{DISTS\_pytorch} at full resolution. The reconstructions are obtained by decoding the final
latent, saved in half precision, with the VAE of Wan.

\paragraph{BD-rate.}
We interpolate the curves with PCHIP in log-rate, as the JVET tool~\cite{jvet-aj2016}, over the common quality interval~\cite{bjontegaard2001}.
BD-rates are computed per sequence and then averaged. A sequence whose two curves have no common interval is left out of the
mean, and we say so. We flag as less reliable the BD-rates computed on a small overlap: below 0.5~dB in PSNR, 0.005 in MS-SSIM,
0.01 in LPIPS and 0.01 in DISTS.

\subsection{Baselines}
HM-16.25~\cite{sullivan2012hevc} and VTM-17.0~\cite{bross2021vvc} in their low-delay configurations, DCVC-RT~\cite{jia2025dcvcrt} and DCVC-FM~\cite{li2024dcvcfm} all use an
intra frame every 32 frames. GLC-Video~\cite{qi2025generative} uses its default settings.

\section{Derivation of the probability model}
\label{sec:supp_derivation}

We derive Eqs.~(8)--(11) for one cell. Let $a = d_t / \|d_t\|$ and $b = r_t / \|r_t\|$ be the unit vectors of the prediction
and of the residual, so that $\rho = \langle a, b \rangle$ (Eq.~(7)). The atoms $z_1, \dots, z_K \in \mathbb{R}^D$ are
independent and distributed as $\mathcal{N}(0, I_D)$. They are generated from the seed of the cell, so they are independent of
$x_t$, of the earlier estimates and of $x_0$, hence of $a$ and $b$. Given $a$ and $b$, the scores of Eq.~(6),
\begin{equation}
  u_k = \langle z_k, a \rangle, \qquad v_k = \langle z_k, b \rangle,
  \label{eq:supp_scores}
\end{equation}
are a linear map of a standard Gaussian vector. The pair $(u_k, v_k)$ is therefore jointly Gaussian, with zero mean, unit
variances $\|a\|^2 = \|b\|^2 = 1$ and covariance $\mathbb{E}[u_k v_k] = a^\top \mathbb{E}[z_k z_k^\top]\, b = \rho$. Pairs
with different $k$ are independent.

\paragraph{Conditional distribution, Eq.~(8).}
Let $\sigma = \sqrt{1 - \rho^2}$ and $\varepsilon_k = (v_k - \rho u_k) / \sigma$. Then $\varepsilon_k$ is Gaussian with zero
mean, $\mathbb{E}[\varepsilon_k u_k] = (\rho - \rho)/\sigma = 0$ and
$\mathbb{E}[\varepsilon_k^2] = (1 - 2\rho^2 + \rho^2)/\sigma^2 = 1$. Being jointly Gaussian with $u_k$ and uncorrelated with it,
$\varepsilon_k$ is independent of $u_k$. Hence
\begin{equation}
  v_k = \rho\, u_k + \sigma\, \varepsilon_k, \qquad \varepsilon_k \sim \mathcal{N}(0, 1),
  \label{eq:supp_cond}
\end{equation}
with $\varepsilon_k$ independent of $u_k$, which is Eq.~(8): $v_k \mid u_k \sim \mathcal{N}(\rho u_k, 1 - \rho^2)$.

\paragraph{Threshold, Eq.~(9).}
Whether atom $k$ is among the $M$ largest $|v_j|$ depends on all $K$ scores. We replace this event by $|v_k| > \tau$, which
involves atom $k$ alone. Since $v_k \sim \mathcal{N}(0, 1)$,
\begin{equation}
  P(|v_k| > \tau) = 2\,\Phi(-\tau).
  \label{eq:supp_tail}
\end{equation}
Setting it to $M/K$ gives Eq.~(9), $\tau = -\Phi^{-1}(M / 2K)$. The number of atoms above $\tau$ is then binomial with mean $M$
and standard deviation $\sqrt{M(1 - M/K)}$, about 8 for $M = 64$: the threshold selects $M$ atoms on average, not exactly $M$. The
coder does not rely on this count, since it stops after the $M$-th selected atom (Sec.~4.3). 

\paragraph{Selection probability, Eq.~(10).}
From \eqref{eq:supp_cond}, given $u_k$,
\begin{equation}
  \begin{aligned}
    P(v_k > \tau \mid u_k) &= \Phi\Big(\frac{\rho u_k - \tau}{\sigma}\Big), \\
    P(v_k < -\tau \mid u_k) &= \Phi\Big(\frac{-\rho u_k - \tau}{\sigma}\Big).
  \end{aligned}
  \label{eq:supp_tails}
\end{equation}
Their sum is even in $u_k$, so it depends only on $|u_k|$. It is Eq.~(10):
$q_k = \Phi\big((\rho|u_k| - \tau)/\sigma\big) + \Phi\big((-\rho|u_k| - \tau)/\sigma\big)$.

\paragraph{Sign probability, Eq.~(11).}
A selected atom takes the sign of $v_k$, and the decoder predicts the sign of $u_k$. If $u_k > 0$, the two signs agree when
$v_k > \tau$; if $u_k < 0$, when $v_k < -\tau$. By \eqref{eq:supp_tails}, in both cases this event has probability
$\Phi\big((\rho|u_k| - \tau)/\sigma\big)$. Dividing by $q_k$, the probability of selection, gives Eq.~(11). The value $u_k = 0$
counts as a positive sign.

\paragraph{Properties.}
For $\rho = 0$, $q_k = 2\Phi(-\tau) = M/K$ and $\pi_k = 1/2$. For $0 < \rho < 1$, both probabilities increase with $|u_k|$.
With $\varphi$ the standard normal density,
\begin{equation}
  \frac{\partial q_k}{\partial |u_k|} = \frac{\rho}{\sigma}
  \Big[\varphi\Big(\frac{\rho|u_k| - \tau}{\sigma}\Big) - \varphi\Big(\frac{\rho|u_k| + \tau}{\sigma}\Big)\Big] > 0
  \label{eq:supp_mono}
\end{equation}
for $|u_k| > 0$, since $|\rho|u_k| - \tau| < \rho|u_k| + \tau$ when $\tau > 0$. Moreover, $\pi_k = A/(A + B)$ with
$A = \Phi\big((\rho|u_k| - \tau)/\sigma\big)$ increasing and $B = \Phi\big((-\rho|u_k| - \tau)/\sigma\big)$ decreasing in
$|u_k|$. Sorting the atoms by decreasing $|u_k|$ therefore sorts them by decreasing $q_k$, the order used by the coder
(Sec.~4.3).

\paragraph{Why the correlation is positive.}
The model needs $\rho > 0$, but the simplest picture of the trajectory predicts the opposite sign. By Eq.~(5),
$r_t = r_{t+1} + d_t$. If a step only corrected the previous residual, moving the estimate toward $x_0$ by a fraction
$c \in (0, 1)$, then $d_t = -c\, r_{t+1}$ and $\rho = -1$. The step also adds content that is not in $x_0$: write
$d_t = -c\, r_{t+1} + e$, with $e$ orthogonal to $r_{t+1}$. Then
\begin{equation}
  \langle d_t, r_t \rangle = \|e\|^2 - c\,(1 - c)\, \|r_{t+1}\|^2,
  \label{eq:supp_rho_sign}
\end{equation}
so $\rho > 0$ if and only if the new error $\|e\|^2$ exceeds $c(1 - c)\|r_{t+1}\|^2$: $d_t$ predicts the residual because it
contains the error that the step has just made, while the correction it contains points against the part of the old residual that
remains. We measure these terms from the inner products $\langle z_k, d_t\rangle$ and $\langle z_k, r_t\rangle$ saved by the
encoder: their mean squares and their mean product over the $K$ atoms estimate $\|d_t\|^2$, $\|r_t\|^2$ and
$\langle d_t, r_t\rangle$. On the trajectory of GVCC (UVG at 1080p, $M = 80$), the condition holds on average: the corrected
share $c$ falls quickly after the first steps, while the new error stays above $c(1-c)$, so $\rho$ is small but positive, as in
Fig.~4. Where it does not hold, the prediction does not help and the cell is written with the lexicographic code, as described
below.

\paragraph{From the derivation to the codec.}
Two details differ from the derivation. First, $u_k$ is normalized by the standard deviation of $\langle z_k, d_t \rangle$ over
the $K$ atoms of the cell, rather than by $\|d_t\|$. Both sides compute it, and the two agree up to sampling error, since
$\langle z_k, d_t \rangle$ has variance $\|d_t\|^2$. Second, with $\lambda > 0$ the encoder does not apply the threshold rule,
so $q_k$ and $\pi_k$ are only approximate (Sec.~4.2). Sec.~\ref{sec:supp_calibration} measures how well they hold.

\section{Coding of the correlation and of the mode bit}
\label{sec:supp_rho}

The paper uses a single symbol, $\rho^\star$, for the quantized correlation of a cell (Secs.~4.2 and 4.3).
In the codec, the selection of Sec.~4.2 and the bitstream of Sec.~4.3 use two different values of the same grid.
Here we detail how these two values are obtained and the role of the mode bit.

\paragraph{Grid.}
The correlation is written with 5~bits, on the grid $\rho_i = (i + \tfrac{1}{2})/32$, $i = 0, \dots, 31$, which holds only
positive values.

\paragraph{Two quantized correlations.}
The selection needs $q_k$ and $\pi_k$ before the atoms are chosen. It uses $\rsel$, the correlation of Eq.~(7) rounded to the
grid. Once the atoms are chosen, the decoder only needs a grid value that both sides use to compute $q_k$ and $\pi_k$; this value
does not have to be $\rsel$. The encoder therefore computes the bits of the entropy code of the cell for each of the 32 grid
values and writes the cheapest one, $\rho^\star$. The decoder reads $\rho^\star$; $\rsel$ is not transmitted. The search over the 32 grid values runs only at the encoder, and its time is included in the encoder time of Tab.~3.

\paragraph{Mode bit.}
One bit per cell selects the entropy code or the lexicographic code of Eq.~(3), \ie the rank of the index set followed by $M$
sign bits. The encoder compares the length of the entropy code, written with $\rho^\star$, with that of the lexicographic code and
writes the shorter. The lexicographic code is used at the first coded step, where there is no prediction, and in the cells where
the prediction does not help, typically when the correlation is weak or negative.

\paragraph{Statistics.}
Tab.~\ref{tab:supp_rho} reports these choices on UVG at 1080p. With $\lambda = 0.4$, $\rho^\star$ differs from $\rsel$ in
94.6\% of the cells and is much larger on average (0.326 against 0.158). The rate-aware selection prefers atoms with a large
$|u_k|$, so the selected set agrees with the prediction more than the measured correlation implies, and a larger $\rho^\star$
codes it with fewer bits. Writing the cells with $\rsel$ instead of $\rho^\star$ would cost 3.7\% more bits of entropy code. With
$\lambda = 0$, the atoms are those of GVCC: $\rho^\star$ and $\rsel$ differ by 0.023 on average, and the gain of $\rho^\star$
is 0.09\%. 

\paragraph{Use of the mode bit.}
The mode bit selects the lexicographic code in 16.7\% of the cells with prediction at $\lambda = 0.4$ and in 41.9\% at
$\lambda = 0$ (Tab.~\ref{tab:supp_rho}, last row): in these cells it is shorter than the entropy code. With the rate-aware
selection the entropy code is therefore more often the shorter one. With $\lambda = 0.4$, the mode bits take about 0.1\% of the
rate and the indices of $\rho^\star$ about 0.4\%.

\begin{table}[t]
  \centering\small
  \setlength{\tabcolsep}{4pt}
  \begin{adjustbox}{max width=\linewidth}\begin{tabular}{lcc}
    \toprule
     & (d) $\lambda = 0.4$ & (c) $\lambda = 0$ \\
    \midrule
    Cells with $\rho^\star \neq \rsel$ & 94.6\% & 57.7\% \\
    Mean $\rho^\star$ / mean $\rsel$ & 0.326 / 0.158 & -- \\
    Bits with $\rsel$ instead of $\rho^\star$ & $+$3.7\% & $+$0.09\% \\
    Cells in the lexicographic code & 16.7\% & 41.9\% \\
    \bottomrule
  \end{tabular}\end{adjustbox}
  \caption{Coding of the correlation on UVG 1080p (all GOPs, $M = 60$--$256$; 84,240 cells with prediction). $\rsel$: the
  measured correlation rounded to the grid, used by the selection. $\rho^\star$: the grid value written in the bitstream, the
  cheapest one. Third row: change in the bits of the entropy-coded cells. Last row: share of the cells with prediction.}
  \label{tab:supp_rho}
\end{table}

\section{The rate-aware selection}
\label{sec:supp_selection}

Sec.~4.2 states that the problem of Eq.~(13) is solved by the $M$ atoms with the smallest $\lambda \Delta R_k - |v_k|$. We prove
this, and we list the approximations under which Eq.~(13) stands for the coding problem.

\paragraph{The exact problem.}
For a set $\mathcal{S}$ of $M$ atoms, let $L(\mathcal{S})$ be the bits of the cell and $A(\mathcal{S})$ the alignment of
$z^\star$ of Eq.~(2) with the residual. The encoder would minimize $\lambda L(\mathcal{S}) - A(\mathcal{S})$ over the
$\binom{K}{M}$ sets. This is combinatorial. $L(\mathcal{S})$ depends on $\mathcal{S}$ through the position of the last selected
atom, through $\rho^\star$, which is chosen after the selection (Sec.~\ref{sec:supp_rho}), and through the choice, made by the mode
bit, between the entropy code and the lexicographic code. $A(\mathcal{S})$ depends on $\mathcal{S}$ through the normalization of
Eq.~(2). Each choice also changes the trajectory, hence the residuals of the later steps.

\paragraph{Approximations.}
We make five approximations.
(i)~\emph{Alignment.} With the signs of Eq.~(2), $\langle w, r_t \rangle / \|r_t\| = \sum_{k \in \mathcal{S}} \mathrm{sign}(v_k)\,
v_k = \sum_{k \in \mathcal{S}} |v_k|$. In high dimension the atoms are nearly orthogonal, so $\mathrm{std}(w)$ is nearly the
same for every set of $M$ atoms, and $A(\mathcal{S})$ is proportional to $\sum_{k \in \mathcal{S}} |v_k|$.
(ii)~\emph{Additive rate.} If the BAC wrote all $K$ position flags, the ideal code length of the cell would be
\begin{equation}
\begin{aligned}
L(S) &= \sum_{k \notin S} -\log_2(1 - q_k) + \sum_{k \in S} \bigl[ -\log_2 q_k - \log_2 s_k \bigr] \\
     &= \sum_{k=1}^{K} -\log_2(1 - q_k) \\
     &\quad + \sum_{k \in S} \bigl[ \log_2(1 - q_k) - \log_2 q_k - \log_2 s_k \bigr] \\
     &= C + \sum_{k \in S} \Delta R_k,
\end{aligned}
\label{eq:supp_additive}
\end{equation}
where $C = \sum_{k=1}^{K} -\log_2(1 - q_k)$ is the cost of writing ``not selected'' for every atom, and $\Delta R_k$ is that of
Eq.~(12): the extra cost of writing atom $k$ as selected instead of not selected. $C$ does not depend on $\mathcal{S}$. The coder
stops after the $M$-th selected atom, so the trailing ``not selected'' flags are not written; \eqref{eq:supp_additive} ignores
this saving.
(iii)~\emph{Fixed correlation.} $q_k$ and $\pi_k$ are computed with $\rsel$, measured before the selection, and are not updated
after it.
(iv)~\emph{Entropy code only.} The choice between the entropy code and the lexicographic code is ignored.
(v)~\emph{One cell at a time.} Each cell is handled independently, step after step, without accounting for the effect of its
atoms on the later steps.

\paragraph{Solution.}
With (i) and (ii), and the constant $C$ dropped, the problem becomes
\begin{equation}
  \mathcal{S}^\star = \arg\min_{\mathcal{S}:\, |\mathcal{S}| = M} \sum_{k \in \mathcal{S}} c_k,
  \qquad c_k = \lambda \Delta R_k - |v_k|,
  \label{eq:supp_sel}
\end{equation}
which is Eq.~(13). Since a selected atom takes the sign of $v_k$, the cost $c_k$ is known before the selection. The objective
is a sum of per-atom costs, and the constraint only fixes the number of atoms. Let $c_{(1)} \le \dots \le c_{(K)}$ be the sorted
costs. The $j$-th smallest cost of any set of $M$ atoms is at least $c_{(j)}$, so the sum over the set is at least
$c_{(1)} + \dots + c_{(M)}$. The $M$ atoms with the smallest costs reach this bound and are therefore a minimizer, unique if
there are no ties. Finding them takes one partial sort of the $K$ costs. For $\lambda = 0$ the solution is the $M$ largest $|v_k|$, the selection of GVCC; the same holds in the limit $\rho \to 0$, where
$q_k \to M/K$ and $\pi_k \to 1/2$ make $\Delta R_k$ the same for every atom.

\paragraph{Effect of the approximations.}
Two measurements bound their effect. The alignment kept by the selection, $\sum_{k \in \mathcal{S}^\star} |v_k|$ divided by the
sum of the $M$ largest $|v_k|$ on the same trajectory, is 0.981, 0.978, 0.974, 0.971 and 0.964 for $M = 60$, 80, 100, 128 and
256 (UVG 1080p, GOPs 1--3, $t = 19, \dots, 4$). The rate assumed by the selection, with $\rsel$, overestimates the real
bitstream by 2.9\% (Sec.~\ref{sec:supp_rate}). Approximation~(v) is the coarsest: the selection changes the later steps of
the trajectory, and Sec.~\ref{sec:supp_control} shows that the quality depends on which atoms are chosen, not only on the
alignment they keep.

\supppart{Part II: Additional experiments}

\section{Calibration of the probability model}
\label{sec:supp_calibration}

\begin{table}[t]
\centering\footnotesize
\setlength{\tabcolsep}{3pt}
\begin{adjustbox}{max width=\columnwidth}
\begin{tabular}{l rrr rrr}
\toprule
 & \multicolumn{3}{c}{Ours ($\lambda=0.4$)} & \multicolumn{3}{c}{w/o selection ($\lambda=0$)} \\
\cmidrule(lr){2-4}\cmidrule(lr){5-7}
 & NLL & unif. & ECE & NLL & unif. & ECE \\
\midrule
Selection $q$ & 0.0569 & 0.0630 & 0.0042 & 0.0618 & 0.0630 & 0.00082 \\
Sign $\pi$    & 0.51   & 1      & 0.24   & 0.80   & 1      & 0.34 \\
\bottomrule
\end{tabular}
\end{adjustbox}
\caption{Calibration of the probability model on UVG 1080p (7 sequences, all GOPs, $M=60$--$256$; probabilities computed with $\rho^\star$, the correlation written in the bitstream).
NLL: ideal bits spent by the coder (lower is better), per atom for the selection and per sign for the sign. Unif.: the same without prediction ($q_k=M/K$, $1$ bit per sign).
ECE (\%): average gap between predicted and observed frequency.}
\label{tab:supp_calibration}
\end{table}

\begin{figure*}[!t]
  \centering
  \includegraphics[width=\textwidth]{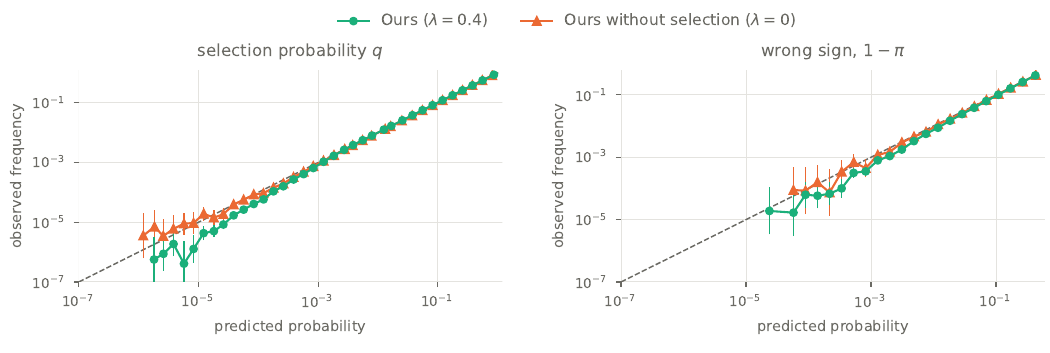}
 \caption{Reliability of the probability model on UVG 1080p (all GOPs, $M=60$--$256$, probabilities with $\rho^\star$;
green: Ours ($\lambda=0.4$), orange: Ours without selection ($\lambda=0$)).
\emph{Left:} atoms grouped by predicted probability of being selected; each point is the observed frequency in its group.
\emph{Right:} the same for the sign, on the selected atoms; we plot the probability of a wrong sign, $1-\pi$, because $\pi$ is close to $1$ for many atoms and a logarithmic axis would not separate them.
The dashed diagonal means predicted $=$ observed; both axes are logarithmic; bars are 95\% Wilson intervals; groups with fewer than 1000 atoms are not shown.}
  \label{fig:supp_calibration}
\end{figure*}

Part~II starts by checking the models of Part~I on real data: first the probabilities, here, then the rate
(Sec.~\ref{sec:supp_rate}). The coder writes the flag ``selected'' of atom $k$ with $-\log_2 q_k$ bits and its sign with
$-\log_2 \pi_k$ bits (Sec.~4.3). These probabilities come from the Gaussian model of Sec.~\ref{sec:supp_derivation}, which
rests on two approximations: the threshold in place of the $M$ largest scores and, for $\lambda > 0$, a selection that is not
the one the model describes (Sec.~4.2). We check two properties. First, the probabilities must be calibrated: an event predicted with probability $p$ must occur with
frequency $p$. Second, they must be informative: they must cost fewer bits than the uniform probabilities that the coder would
use without the prediction, $M/K$ for the selection of an atom and $1/2$ for its sign, which is our model with $\rho = 0$.

\paragraph{Protocol.}
We use all the GOPs of UVG at 1080p and $M = 60$--$256$, for Ours ($\lambda = 0.4$) and Ours without selection ($\lambda = 0$):
1170 encoded GOPs, with $1.38 \times 10^9$ atoms and $1.05 \times 10^7$ selected atoms for each value of $\lambda$. The
probabilities are computed with $\rho^\star$, the value that the decoder uses. The statistics are computed on CPU from records
saved by the encoder; the bitstreams rebuilt from the records are identical, byte for byte, to the real ones.

\paragraph{Metrics.}
To check that the probabilities are right, we group the atoms by predicted probability and compare, in each group, the
predicted probability with the observed frequency. This is the reliability diagram of Fig.~\ref{fig:supp_calibration}: a
calibrated model lies on the diagonal. The expected calibration error (ECE) is the mean distance from the diagonal, weighted by
the number of atoms in each group. To check that they are useful, we use the negative log-likelihood (NLL): the mean of
$-\log_2$ of the probability of the outcome that occurred, that is, the ideal number of bits that the coder spends per atom. We compare it with the uniform probabilities: $q_k = M/K$ for every atom, and one bit per sign, as in the lexicographic code.
The results are in Fig.~\ref{fig:supp_calibration} and Tab.~\ref{tab:supp_calibration}.

\paragraph{Selection and sign probabilities.}
For each atom the model predicts two things: the probability $q_k$ that the atom is selected, and the probability $\pi_k$ that its sign is the one predicted by the decoder, the sign of $u_k$.
Both are well calibrated (Fig.~\ref{fig:supp_calibration} and the ECE in Tab.~\ref{tab:supp_calibration}): when we group the atoms by predicted probability, the fraction that is actually selected (or has the predicted sign) is almost exactly the predicted one. The average gap between the two (the ECE) is only $0.004\%$ for the selection and $0.24\%$ for the sign.
Calibration alone is not enough: giving the same probability $M/K$ to every atom is also calibrated, since exactly $M$ atoms out of $K$ are selected, but it tells nothing about which ones.
We therefore also check that the probabilities are informative (NLL against uniform, Tab.~\ref{tab:supp_calibration}). Coding the position flags with $q_k$ costs $0.0569$ bits per atom, against $0.0630$ with the uniform probability $M/K$ (the cost without prediction), about $10\%$ less.
A sign costs $0.51$ bits instead of $1$, about half. With $\lambda=0$ it costs $0.80$ bits: the rate-aware selection prefers atoms whose sign is cheap to code, that is, easy to predict.

\paragraph{Effect of the rate-aware selection.}
The model of Sec.~\ref{sec:supp_derivation} describes a selection that keeps the atoms with the largest $|v_k|$. This is what the encoder does with $\lambda=0$, and there the probabilities are almost perfectly calibrated
(ECE of $q_k$: $0.0008\%$, Tab.~\ref{tab:supp_calibration}).
With $\lambda=0.4$ the encoder also prefers atoms that are cheap to code, which the model does not take into account:
the selected atoms are more predictable than $\rho_{\mathrm{sel}}$ implies.
This is why the bitstream carries $\rho^\star$, chosen by the encoder after the selection as the grid value that gives the shortest file: it fits the atoms that were actually selected (Sec.~\ref{sec:supp_rho}).

In short, the probabilities are calibrated and informative: the position flags cost about $10\%$ less than with uniform probabilities, and the signs about half.
Sec.~\ref{sec:supp_rate} then checks that the files cost what these probabilities imply.
\section{Rate of the model and real bitstream}
\label{sec:supp_rate}

\begin{figure*}[!t]
  \centering
  \includegraphics[width=\textwidth]{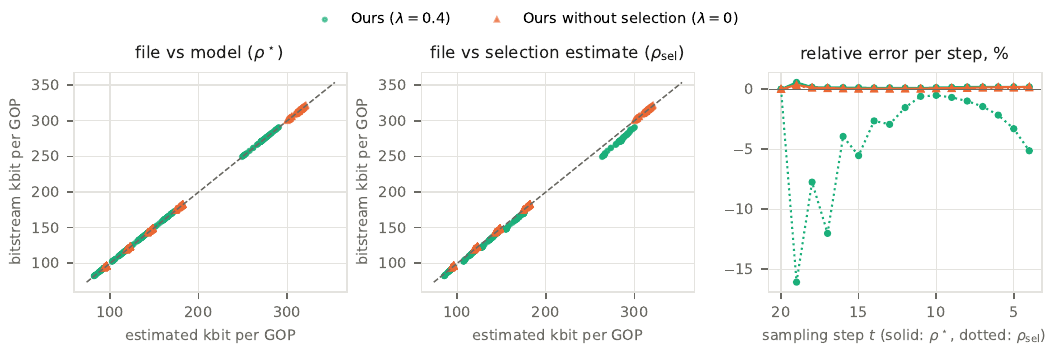}
  \caption{Rate of the model against the real bitstream (UVG 1080p, all GOPs, $M = 60$--$256$). Left: bitstream size against the
  ideal cost of the model with $\rho^\star$, one point per GOP. Middle: against the rate assumed by the selection, with $\rsel$.
  Right: relative error per sampling step (solid: $\rho^\star$; dotted: $\rsel$); at $t = 20$ every cell uses the lexicographic
  code.}
  \label{fig:supp_rate}
\end{figure*}

After the probabilities, we check the coder that uses them. Sec.~4.3 states that the BAC adds a small overhead and that all the
rates of Sec.~5 are measured on the real files. Here we compare the files with the rates that the model predicts.

\paragraph{Composition of the file.}
The size of every file is rebuilt exactly from its parts (Sec.~\ref{sec:supp_impl}): the 32-bit header, the raw bits (mode bits,
indices of $\rho^\star$ and cells in the lexicographic code), the padding to a byte, and the range coder, which adds about 215
bits per GOP to the ideal cost of its flags. The bits of the files match the rates of the paper for 585 of the 585 encoded GOPs
(117 GOPs, 5 values of $M$).

\paragraph{Two estimates.}
We compare the real files with two estimates of their size: the ideal cost of the model with $\rho^\star$, which uses the probabilities that the coder writes with, and the rate assumed by the selection, with $\rho_{\mathrm{sel}}$.
Fig.~\ref{fig:supp_rate} (left) plots the size of each file against the ideal cost of the model: all the points lie on the diagonal. The file is $0.18\%$ (250 bits) longer per GOP, and $0.17\%$ per step on average (right, solid):
the overhead is negligible at every step.
Fig.~\ref{fig:supp_rate} (middle) does the same with the rate assumed by the selection. With $\lambda = 0.4$ the points lie below the diagonal: this rate is $2.9\%$ higher than the file per GOP, $3.95\%$ per step on average, and up to $16\%$ at $t = 19$ (right, dotted).
The reason is that the selection makes the selected atoms more predictable than $\rho_{\mathrm{sel}}$ implies, and the encoder then writes them with a larger $\rho^\star$ (Sec.~\ref{sec:supp_rho}). By construction, this rate never underestimates the cost with $\rho^\star$, which is the cheapest grid value.
With $\lambda = 0$, both estimates are within $0.13\%$ of the file.

\section{Alignment and quality: a random control}
\label{sec:supp_control}

\begin{table}[t]
  \centering\footnotesize
  \setlength{\tabcolsep}{3pt}
  \begin{adjustbox}{max width=\linewidth}\begin{tabular}{lcccc}
    \toprule
    & alignment with & bits & $\Delta$PSNR & $\Delta$LPIPS \\
    & the residual & vs (b) & (dB) & \\
    \midrule
    (c) Ours w/o selection & 1 & $-$6.0\% & 0 & 0 \\
    (d) Ours & 0.958 & $-$19.9\% & $+$0.131 (19) & $-$0.0117 (21) \\
    Control, seed 1 & 0.956 & $-$4.5\% & $-$0.088 (0) & $+$0.0001 (8) \\
    Control, seed 2 & 0.955 & $-$4.5\% & $-$0.077 (3) & $+$0.0000 (7) \\
    \bottomrule
  \end{tabular}\end{adjustbox}
  \caption{Random control. \emph{Alignment with the residual:} the sum of $|v_k|$ over the chosen atoms, relative to that of the $M$ largest $|v_k|$ (1: no swap).
    \emph{Bits:} relative to (b).
    $\Delta$: difference with (c) on the same GOPs, mean over the GOPs (lower LPIPS is better); in parentheses, the GOPs out of 21 where the quality is better than that of (c).}
  \label{tab:supp_control}
\end{table}

The rate-aware selection swaps some of the atoms of GVCC for cheaper ones, with a slightly lower alignment with the residual: at 1080p the chosen atoms keep 96--98\% of the alignment of GVCC's atoms
(Sec.~\ref{sec:supp_selection}). Yet at the same $M$ the decoded quality is higher, not lower (Tab.~\ref{tab:supp_control}, described below).
Does the gain come from the swaps themselves, or from the atoms that the selection brings in? We test it with a control.

\paragraph{Protocol.}
On UVG at 720p with $M = 128$, we encode the first three GOPs of the 7 sequences once more. The control starts from the $M$ atoms of GVCC and swaps some of them at random, without using $d_t$ or the rate.
In each cell it makes the same number of swaps as Ours (39 per cell on average, none at $t = 20$), with atoms of the same ranks by $|v_k|$ as those of Ours, but chosen at random. Each atom takes the sign of $v_k$, as in GVCC.
Everything else is the codec of the paper; we run two random seeds. Tab.~\ref{tab:supp_control} compares the control with rows (c) and (d) on the same GOPs.

\begin{table*}[!t]
\centering\scriptsize
\setlength{\tabcolsep}{4pt}
\begin{tabular}{llccccc}
\toprule
Dataset & BD-rate (\%) & PSNR & MS-SSIM & LPIPS & seq.\ in favour & small overlap (P / M / L) \\
\midrule
UVG 1080p & (d) vs (b) & $-17.7$ {\scriptsize [$-23.0$, $-12.7$]} & $-13.4$ {\scriptsize [$-22.9$, $-7.1$]} & $-22.4$ {\scriptsize [$-39.4$, $-10.9$]} & 7/7 / 7/7 / 7/7 & 0 / 0 / 1 \\
 & (d) vs (a) & $-48.1$ {\scriptsize [$-51.6$, $-44.7$]} & $-44.9$ {\scriptsize [$-51.4$, $-40.6$]} & $-50.6$ {\scriptsize [$-62.0$, $-43.0$]} & 7/7 / 7/7 / 7/7 & 0 / 0 / 1 \\
 & (c) vs (b) & $-2.5$ {\scriptsize [$-3.5$, $-1.7$]} & $-2.4$ {\scriptsize [$-3.4$, $-1.6$]} & $-2.3$ {\scriptsize [$-3.3$, $-1.4$]} & 7/7 / 7/7 / 7/7 &  \\
 & (c) vs (a) & $-38.2$ {\scriptsize [$-38.9$, $-37.6$]} & $-37.8$ {\scriptsize [$-38.5$, $-37.1$]} & $-37.2$ {\scriptsize [$-38.0$, $-36.5$]} & 7/7 / 7/7 / 7/7 &  \\
 & (b) vs (a) & $-36.6$ {\scriptsize [$-36.9$, $-36.4$]} & $-36.3$ {\scriptsize [$-36.5$, $-36.0$]} & $-35.8$ {\scriptsize [$-36.0$, $-35.5$]} & 7/7 / 7/7 / 7/7 &  \\
\midrule
MCL-JCV 1080p & (d) vs (b) & $-17.0$ {\scriptsize [$-21.2$, $-13.2$]} & $-12.2$ {\scriptsize [$-17.2$, $-7.8$]} & $-19.2$ {\scriptsize [$-27.0$, $-11.9$]} & 30/30 / 30/30 / 27/30 & 1 / 0 / 3 \\
 & (d) vs (a) & $-47.6$ {\scriptsize [$-50.5$, $-45.2$]} & $-44.0$ {\scriptsize [$-47.4$, $-41.1$]} & $-48.5$ {\scriptsize [$-53.7$, $-43.7$]} & 30/30 / 30/30 / 30/30 & 1 / 0 / 3 \\
 & (c) vs (b) & $-2.7$ {\scriptsize [$-3.5$, $-1.9$]} & $-2.5$ {\scriptsize [$-3.3$, $-1.8$]} & $-2.4$ {\scriptsize [$-3.2$, $-1.7$]} & 30/30 / 30/30 / 30/30 &  \\
 & (c) vs (a) & $-38.4$ {\scriptsize [$-38.9$, $-37.9$]} & $-37.9$ {\scriptsize [$-38.5$, $-37.4$]} & $-37.5$ {\scriptsize [$-38.1$, $-37.0$]} & 30/30 / 30/30 / 30/30 &  \\
 & (b) vs (a) & $-36.7$ {\scriptsize [$-36.8$, $-36.6$]} & $-36.3$ {\scriptsize [$-36.4$, $-36.2$]} & $-36.0$ {\scriptsize [$-36.2$, $-35.8$]} & 30/30 / 30/30 / 30/30 &  \\
\midrule
UVG 720p & (d) vs (b) & $-27.4$ {\scriptsize [$-33.9$, $-21.7$]} & $-20.8$ {\scriptsize [$-30.4$, $-14.1$]} & $-39.1$ {\scriptsize [$-49.1$, $-30.2$]} & 7/7 / 7/7 / 6/6 & 0 / 0 / 3 \\
 & (d) vs (a) & $-54.7$ {\scriptsize [$-59.0$, $-50.8$]} & $-49.9$ {\scriptsize [$-56.4$, $-45.3$]} & $-61.8$ {\scriptsize [$-68.6$, $-55.8$]} & 7/7 / 7/7 / 6/6 & 0 / 0 / 3 \\
 & (c) vs (b) & $-5.8$ {\scriptsize [$-7.0$, $-4.9$]} & $-5.6$ {\scriptsize [$-6.9$, $-4.6$]} & $-5.3$ {\scriptsize [$-6.5$, $-4.4$]} & 7/7 / 7/7 / 7/7 &  \\
 & (c) vs (a) & $-40.7$ {\scriptsize [$-41.4$, $-40.1$]} & $-40.1$ {\scriptsize [$-41.0$, $-39.4$]} & $-39.3$ {\scriptsize [$-40.2$, $-38.4$]} & 7/7 / 7/7 / 7/7 &  \\
 & (b) vs (a) & $-37.0$ {\scriptsize [$-37.2$, $-36.9$]} & $-36.6$ {\scriptsize [$-36.7$, $-36.4$]} & $-35.9$ {\scriptsize [$-36.4$, $-35.3$]} & 7/7 / 7/7 / 7/7 &  \\
\bottomrule
\end{tabular}
\caption{Mean per-sequence BD-rates (\%) with 95\% bootstrap intervals over the sequences (10,000 resamplings).
(a) GVCC, (b) GVCC + lexicographic code, (c) Ours without selection, (d) Ours.
\emph{Seq. in favour:} sequences with a negative BD-rate, out of those that have one (PSNR / MS-SSIM / LPIPS); a sequence whose two curves have no common quality interval has no BD-rate.
\emph{Small overlap:} sequences whose common quality interval is below 0.5~dB, 0.005 and 0.01 (PSNR / MS-SSIM / LPIPS), whose BD-rate is less reliable. The FID has one curve per dataset (Tab.~1 of the paper), hence no interval.}
\label{tab:supp_ci}
\end{table*}

\paragraph{Results.}
The control gives up as much alignment as Ours: the atoms of Ours keep 95.8\% of the alignment of those of GVCC, and those of the control 95.5\% and 95.6\% for the two seeds (Tab.~\ref{tab:supp_control}). But it gains nothing from it. Compared with (c), the atoms of GVCC written with our code, its PSNR is lower by 0.08~dB
(on all 7 sequences, and in 21 and 18 of the 21 GOPs for the two seeds) and its LPIPS does not change; its atoms also cost 1.6\% more bits, since random atoms are not the cheap ones.
Ours, with the same loss of alignment, improves instead: 0.13~dB in PSNR and 0.012 in LPIPS over (c), with 14.9\% fewer bits, and 0.21~dB in PSNR over the control.
So the loss of alignment is not what decides the quality. It costs quality when the swaps are random, and not when the selection makes them: what matters is which atoms are taken.
The selection takes the atoms that the model makes cheap, that is, those with a large $|u_k|$ and a sign equal to that of $u_k$. These atoms are also more aligned with $d_t$, the direction that the decoder predicts for the
residual (0.47, against 0.26 for the atoms of GVCC).

\section{Confidence of the main results}
\label{sec:supp_ci}

We now extend the evaluation of the paper, starting from the reliability of its main BD-rates. They can vary for two reasons: the
choice of the sequences and the seed of the codec.

\paragraph{Sequences.}
Tab.~\ref{tab:supp_ci} gives 95\% bootstrap intervals of the mean per-sequence BD-rates of Tabs.~1 and~2 of the paper and of the
720p results of Sec.~\ref{sec:supp_720p}: the sequences are resampled with replacement 10{,}000 times, the same sequences for both
codecs. Against GVCC with the lexicographic code, every interval excludes zero; in PSNR, it is $[-23.0, -12.7]$ on UVG and
$[-21.2, -13.2]$ on MCL-JCV. Every sequence is in favour, except 3 of the 30 sequences of MCL-JCV in LPIPS. The intervals are wider
on UVG, which has only 7 sequences. The table also counts the sequences whose two curves share a small quality interval, whose
BD-rates are less reliable: at 1080p, at most 3 of 30 in LPIPS. The FID of Tab.~1 has one curve per dataset and no interval.

\paragraph{Seed.}
All the results use the seed 42 of GVCC, which sets both the codebook and the initial noise, so the intervals above do not include
the variation due to the seed. To measure it, we repeat the codec of the paper with the seeds 0 and 1 on UVG at 1080p, with
$M = 128$, on GOPs 1 and 2 of the 7 sequences, with $\lambda = 0$ and $0.4$. With every seed, Ours spends about 12\% fewer
bits than GVCC with the lexicographic code and Ours without selection about 3\%, and at the same $M$ the rate-aware selection
improves PSNR and LPIPS. Per sequence, the saving changes by about one point from one seed to another, against about eleven points
from one sequence to another: the seed is a much smaller source of variation than the content, which the intervals of
Tab.~\ref{tab:supp_ci} account for.

\section{Results at 720p}
\label{sec:supp_720p}

\begin{figure*}[!t]
  \centering
  \includegraphics[width=\textwidth]{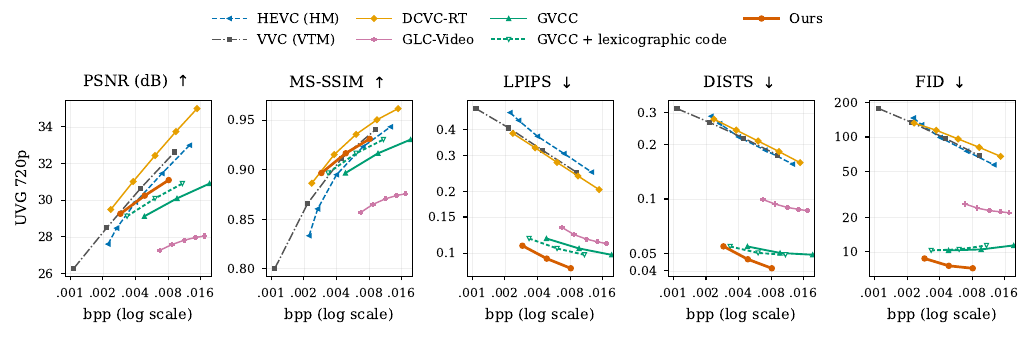}
  \caption{Rate--quality curves at 720p on UVG (7 whole sequences; $M = 64$, 128, 256 for GVCC, GVCC + lexicographic code and
  ours), with HEVC (HM), VVC (VTM), DCVC-RT and GLC-Video; DCVC-FM was evaluated at 1080p only. Rate, LPIPS, DISTS and FID on log
  axes.}
  \label{fig:supp_rd720}
\end{figure*}

Next, we change the resolution. Tab.~2 of the paper gives the 720p results only as
BD-rates against GVCC, in PSNR and LPIPS; here we give the curves, the other metrics and the comparison with GVCC + lexicographic
code.

\paragraph{Protocol.}
We use Wan~2.1-14B on UVG downscaled to $1280 \times 720$ (Sec.~\ref{sec:supp_impl}), the 7 whole sequences (117 GOPs), and
$M = 64$, 128, 256. Rates are measured on the bitstream files. Fig.~\ref{fig:supp_rd720} shows the curves and
Tab.~\ref{tab:supp_720p} the BD-rates.

\paragraph{Results.}
At 720p the savings are larger than at 1080p: over GVCC with the lexicographic code Ours saves about 27\% in PSNR and 39\% in LPIPS (against 18\% and 22\% at 1080p, Tab.~1),
and over GVCC itself about 55\% and 62\% (Tab.~2). Sec.~\ref{sec:supp_m_res} analyzes why the gain depends on the resolution.
The PSNR gain holds on all seven sequences. The LPIPS value is a mean over six, because on Beauty the two curves have no common quality interval, and the DISTS curves of Ours overlap little on every sequence,
so we do not rely on their BD-rates; at the same rate, the DISTS difference has the same sign as the others.
The FID of Ours has no BD-rate, because its curve lies entirely below that of GVCC and the two share no FID interval. We compare at the same rate instead, where it is about 3 lower than that of GVCC with the lexicographic code.
The trend with $M$ points the same way: the FID of GVCC worsens as $M$ grows (from 10.3 to 11.4), while that of ours improves (from 8.8 to 7.2).

\begin{table}[t]
  \centering\small
  \setlength{\tabcolsep}{4pt}
  \begin{adjustbox}{max width=\linewidth}\begin{tabular}{lccccc}
    \toprule
    BD-rate (\%) & PSNR & MS-SSIM & LPIPS & DISTS & FID \\
    \midrule
    (b) vs (a) & $-$37.0 & $-$36.6 & $-$35.9 & $-$37.9$^\ddagger$ & $-$40.4$^\S$ \\
    (c) vs (b) & $-$5.8 & $-$5.6 & $-$5.3 & $-$5.7$^\ddagger$ & $-$7.7$^\S$ \\
    (d) vs (b) & $-$27.4 & $-$20.8 & $-$39.1$^\dagger$ & $-$44.6$^\ddagger$ & -- \\
    (d) vs (a) & $-$54.7 & $-$49.9 & $-$61.8$^\dagger$ & $-$65.6$^\ddagger$ & -- \\
    \midrule
    (d) $-$ (b), same rate & $+$0.49~dB & $+$0.0064 & $-$0.0154 & $-$0.0055 & $-$2.89 \\
    \bottomrule
  \end{tabular}\end{adjustbox}
\caption{BD-rates on UVG at 720p: mean of the per-sequence BD-rates (FID: one curve over all the sequences); last row: difference at the same rate.
(a) GVCC, (b) GVCC + lexicographic code, (c) Ours w/o selection, (d) Ours.
$^\dagger$Six sequences: on Beauty the LPIPS curves have no common interval.
$^\ddagger$Small overlap (below 0.01), less reliable: six sequences of seven for (b) and (c), all seven for (d).
$^\S$The FID of GVCC worsens as $M$ grows, so the BD-rate weights the higher $M$ more.
--: no common FID interval.}
  \label{tab:supp_720p}
\end{table}

\section{Wan 2.1-1.3B}
\label{sec:supp_13b}

After the resolution, we change the size of the model. Sec.~5.3 states that the trend of the ablation of Tab.~2 also holds for
the smaller Wan~2.1-1.3B model.

\begin{figure*}[!t]
  \centering
  \includegraphics[width=\textwidth]{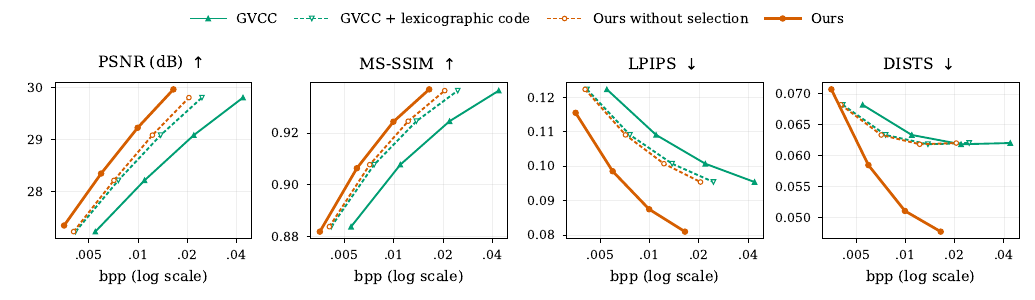}
  \caption{Wan~2.1-1.3B on UVG at $848 \times 480$, 7 whole sequences, $K = 16{,}384$, $M = 32$, 64, 128, 256: rate--quality
  curves, mean over the sequences at each $M$. GVCC, GVCC + lexicographic code and Ours without selection decode the same video
  and differ only in bpp.}
  \label{fig:supp_13b}
\end{figure*}

\paragraph{Protocol.}
We use Wan~2.1-1.3B on UVG at $848 \times 480$ (480p), with the codec of Sec.~\ref{sec:supp_impl}, $K = 16{,}384$, the $K$ of all our other experiments, and $M = 32$, 64, 128 and 256. We code the 7 whole
sequences (18 GOPs per sequence, 9 for ShakeNDry) and measure the rates on the bitstream files. Fig.~\ref{fig:supp_13b} shows the
curves and Tab.~\ref{tab:supp_13b} the BD-rates.

\paragraph{Results.}
Tab.~\ref{tab:supp_13b} follows the trend of Tab.~2 on all four metrics. The lexicographic code gives the largest part of the
saving over GVCC, our entropy code adds a small further gain, and the rate-aware selection gives a large improvement over Ours
without selection (Fig.~\ref{fig:supp_13b}): in total, Ours needs about half of the bits of GVCC, or less, at the same quality.
At the same $M$, the saving over GVCC with the lexicographic code grows with $M$, from 14.8\% at $M = 32$ to 33.1\% at $M = 256$,
and the PSNR is slightly higher, as at the other resolutions (Sec.~\ref{sec:supp_m_res}). The LPIPS BD-rate of Ours is a mean over
six sequences, because on Beauty its curves have no common quality interval with those of the baselines. The DISTS curves overlap
little on most sequences, so, as at 720p, we do not rely on their BD-rates.

\begin{table}[t]
  \centering\small
  \setlength{\tabcolsep}{4pt}
  \begin{adjustbox}{max width=\linewidth}\begin{tabular}{lcccc}
    \toprule
    BD-rate (\%) vs GVCC & PSNR & MS-SSIM & LPIPS & DISTS \\
    \midrule
    GVCC + lex.\ code & $-$33.6 & $-$32.6 & $-$31.8 & $-$33.0$^\ddagger$ \\
    Ours without selection & $-$39.1 & $-$37.7 & $-$36.6 & $-$38.4$^\ddagger$ \\
    Ours & $-$54.5 & $-$48.2 & $-$65.4$^\dagger$ & $-$63.4$^\ddagger$ \\
    \bottomrule
  \end{tabular}\end{adjustbox}
  \caption{Ablation with Wan~2.1-1.3B, in the format of Tab.~2 with MS-SSIM and DISTS added: BD-rate relative to GVCC. UVG at $848 \times 480$, 7 whole
  sequences, $K = 16{,}384$, $M = 32$, 64, 128, 256. $^\dagger$Six sequences: on Beauty, the LPIPS curves have no common interval
  (Bosphorus: small overlap). $^\ddagger$Small overlap (below 0.01) on five of the seven sequences for GVCC + lexicographic code and
  Ours without selection, on six for Ours; less reliable.}
  \label{tab:supp_13b}
\end{table}

\section{Dependence on the number of atoms and on the resolution}
\label{sec:supp_m_res}

\begin{figure*}[!t]
  \centering
  \includegraphics[width=\textwidth]{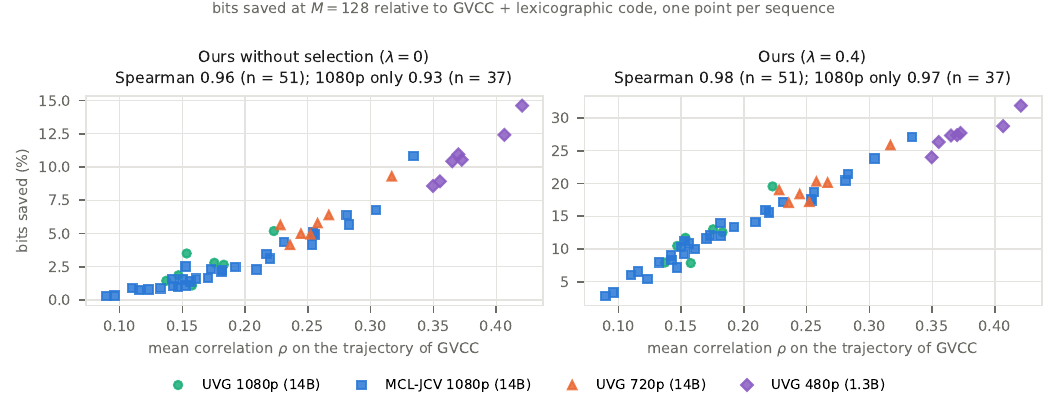}
  \caption{Bits saved at $M = 128$ over GVCC + lexicographic code against the mean correlation $\rho$ on the trajectory of GVCC,
  one point per sequence: UVG and MCL-JCV at 1080p and UVG at 720p with Wan 2.1-14B, UVG at $848 \times 480$ with Wan 2.1-1.3B
  ($K = 16{,}384$). Left: our code alone ($\lambda = 0$, the atoms of GVCC). Right: Ours. Rates of the real files.}
  \label{fig:supp_corr_savings}
\end{figure*}

\paragraph{Why the savings grow with $M$ and at lower resolution.}
At the same number of atoms $M$, the savings of Ours over GVCC with the lexicographic code grow with $M$ and as the resolution decreases (Tab.~\ref{tab:supp_m_res}; at 480p the model is the smaller Wan~2.1-1.3B).
Most of the gain comes from the rate-aware selection, since our code alone saves much less.
The savings follow the correlation $\rho$ between the prediction and the residual, measured on the trajectory of GVCC: the better the decoder predicts the residual, the cheaper the atoms.
Across sequences the savings grow with $\rho$ almost monotonically (Fig.~\ref{fig:supp_corr_savings}), and the sequences at lower resolution lie on the same trend, further to the right, because their mean $\rho$ is larger.
So why does $\rho$ grow with $M$ and at lower resolution?
With more atoms, the noise injected at each step is better aligned with the residual, so more of the residual left by the previous step is removed, while the new error that the step itself adds to the estimate $\hat{x}_{0|t}$ stays about the same.
What remains is then mostly this new error, which is exactly what the prediction $d_t$ contains, so $d_t$ predicts a larger part of the residual.
The measurements agree: at the same step, the residual left by the previous step is about a fifth smaller with $M = 256$ than with $M = 60$, while the new error hardly changes.
The resolution seems to act in the same way. A smaller latent has fewer elements, so the same $M$ means more atoms per element, and at the same number of atoms per element $\rho$ is similar at 720p and 1080p (0.184 at $M = 64$ at 720p against 0.181 at 1080p interpolated at $M = 144$, which has 2.25 times more latent elements,
and 0.260 at $M = 128$ against 0.253 extrapolated at $M = 288$). Two points are few, but they are consistent with this reading.

\begin{table}[t]
  \centering\small
  \setlength{\tabcolsep}{5pt}
  \begin{adjustbox}{max width=\linewidth}\begin{tabular}{lcccc}
    \toprule
     & \multicolumn{2}{c}{1080p (14B)} & 720p (14B) & 480p (1.3B) \\
    \cmidrule(lr){2-3}
    $M$ & UVG & MCL-JCV & UVG & UVG \\
    \midrule
    \multicolumn{5}{l}{bits (\%) at the same $M$} \\
    60 / 64 & $-$5.8 & $-$5.7 & $-$13.2 & $-$21.5 \\
    128 & $-$11.9 & $-$12.7 & $-$19.7 & $-$27.6 \\
    256 & $-$17.6 & $-$18.6 & $-$25.2 & $-$33.1 \\
    \midrule
    \multicolumn{5}{l}{mean $\rho$ on the trajectory of GVCC} \\
    60 / 64 & 0.093 & 0.102 & 0.184 & 0.285 \\
    128 & 0.169 & 0.188 & 0.260 & 0.378 \\
    256 & 0.241 & 0.264 & 0.345 & 0.476 \\
    \bottomrule
  \end{tabular}\end{adjustbox}
  \caption{Top: bits (\%) of Ours at the same $M$, relative to GVCC + lexicographic code. Bottom: mean $\rho$ over the cells with
  a prediction, on the trajectory of GVCC ($\lambda = 0$), whole sequences. First row: $M = 60$ at 1080p, $M = 64$ at 720p and
  480p. 480p: Wan~2.1-1.3B with $K = 16{,}384$ on UVG at $848 \times 480$.}
  \label{tab:supp_m_res}
\end{table}

\section{Temporal consistency and GOP boundaries}
\label{sec:supp_temporal}

The previous sections measure the quality frame by frame. Here we look at how consecutive frames follow each other. Sec.~5.2
states that, at the same rate, our temporal consistency is comparable to that of GVCC with the lexicographic code. This
baseline decodes the same video as GVCC, and so does the run at $\lambda = 0$, which we therefore use as the GVCC baseline.

\paragraph{Metrics.}
We use the temporal metrics of GVCC, on all pairs of consecutive frames of the whole sequences, GOP boundaries included.
$E_{\mathrm{warp}}$~\cite{lai2018blind} is the mean absolute RGB error between a decoded frame and the previous decoded frame
warped onto it, with the optical flow of the original pair (RAFT~\cite{teed2020raft}) and a forward--backward consistency mask.
tOF~\cite{chu2020tecogan} measures how much the motion of the decoded video differs from that of the original: it is the mean
norm of the difference between the optical flows of the decoded and of the original pair (Farneb{\"a}ck~\cite{farneback2003two}).
CLIP-F is the cosine similarity of the CLIP ViT-B/32 embeddings~\cite{radford2021clip} of consecutive decoded frames.
For the original video, $E_{\mathrm{warp}}$ and CLIP-F are given as a reference.
At the GOP boundaries, we also measure the LPIPS of the two frames next to each boundary, against the original, and the jump:
the absolute difference between the mean absolute change across the boundary of the decoded and of the original frames
(0--255 scale).

\paragraph{Results.}
Tab.~\ref{tab:supp_temporal} compares the two methods at the same rate. Ours is the run at $M = 80$; since it spends fewer bits
than GVCC at $M = 80$, we interpolate GVCC at our rate between its runs at $M = 60$ and $M = 80$, as in Tab.~4 of the paper.
At the same rate, ours is comparable to GVCC: it is better on the metrics that compare consecutive
frames and, at the GOP boundaries, the jump is clearly smaller. The only exception is tOF, which is slightly higher, but the
difference is within the variability across sequences.
This is what we expect. Our method codes each GOP independently, as GVCC does, and uses no information across frames, so the
temporal metrics follow the quality of the decoded frames, which at the same rate is higher for Ours. At the boundaries, the two
frames next to them are closer to the original, so the jump is closer to that of the original video. The savings of our method
therefore do not come at the cost of temporal consistency.

\begin{table}[t]
  \centering\small
  \setlength{\tabcolsep}{4pt}
  \begin{adjustbox}{max width=\linewidth}\begin{tabular}{lccc}
    \toprule
    UVG 1080p & GVCC & Ours & $\Delta$ (\%) \\
    \midrule
    $E_{\mathrm{warp}}$ $\downarrow$ & 0.00949 & 0.00924 & $-$2.6 \\
    tOF $\downarrow$ & 0.821 & 0.833 & $+$1.5 \\
    CLIP-F $\uparrow$ & 0.99335 & 0.99357 & $+$0.02 \\
    LPIPS inside the GOPs $\downarrow$ & 0.1368 & 0.1281 & $-$6.4 \\
    LPIPS at the boundaries $\downarrow$ & 0.1455 & 0.1346 & $-$7.5 \\
    Jump at the boundaries $\downarrow$ & 2.92 & 2.36 & $-$19.2 \\
    \bottomrule
  \end{tabular}\end{adjustbox}
  \caption{Temporal consistency on UVG at 1080p, at the same rate (means over the 7 whole sequences). Ours: $M = 80$. GVCC:
  the run at $\lambda = 0$, which decodes the same video as GVCC and GVCC + lexicographic code, interpolated at our rate.
  $\Delta$: relative change of Ours with respect to GVCC. Original video: $E_{\mathrm{warp}}$ 0.00997, CLIP-F 0.99316.}
  \label{tab:supp_temporal}
\end{table}

\paragraph{Overlapping GOPs.}
The jumps at the boundaries come from coding each GOP independently, as GVCC does and our method does not change: the last frame
of a GOP and the first frame of the next are two separate reconstructions, so they can differ. A simple remedy is to let
consecutive GOPs share frames: both GOPs code the shared frames, and the decoder blends their two reconstructions linearly
(Tab.~\ref{tab:supp_overlap}). With one shared frame, the decoded frame is the mean of the two, so the jump is split into two
smaller steps. In practice, the largest jump at a boundary falls to the level of the jumps inside a GOP, for both GVCC and ours,
for a few percent more bits. Five shared frames cost much more and leave a larger jump than one. At 720p, one shared frame has the
same effect, and reduces the peak at the boundary to about a third.
The saving of our method over GVCC with the lexicographic code does not change with the overlap, at 1080p and at 720p: the overlap
acts on the jumps between GOPs, and our method on the bits inside each GOP, so the two are complementary.

\begin{table}[t]
  \centering\footnotesize
  \setlength{\tabcolsep}{3pt}
  \begin{adjustbox}{max width=\linewidth}\begin{tabular}{lccccccc}
    \toprule
     & & & \multicolumn{2}{c}{Largest jump} & \multicolumn{2}{c}{PSNR (dB)} \\
    \cmidrule(lr){4-5}\cmidrule(lr){6-7}
    Overlap & Extra bits & Bits of Ours & GVCC & Ours & GVCC & Ours \\
    \midrule
    None & -- & $-$7.77\% & 2.80 & 2.26 & 29.55 & 29.66 \\
    1 frame & $+$2.3\% & $-$7.75\% & 0.78 & 0.82 & 29.63 & 29.72 \\
    5 frames & $+$12.8\% & $-$7.86\% & 1.27 & 1.49 & 29.75 & 29.82 \\
    \midrule
    Inside a GOP & & & 0.79 & 0.97 & & \\
    \bottomrule
  \end{tabular}\end{adjustbox}
  \caption{GOPs sharing frames (UVG 1080p, first four GOPs, $M = 80$; shared frames blended linearly). Extra bits: over the four
  GOPs. Bits of Ours: relative to GVCC + lexicographic code with the same overlap. Largest jump at a boundary and PSNR on the
  frames common to all settings. Last row: largest jump between consecutive frames inside a GOP.}
  \label{tab:supp_overlap}
\end{table}

\begin{figure*}[!t]
  \centering
  \includegraphics[width=\textwidth]{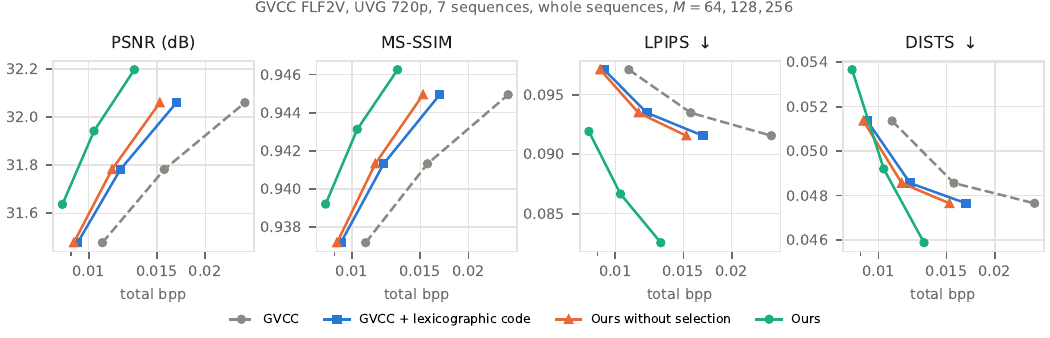}
  \caption{GVCC-FLF2V on UVG 720p (7 whole sequences, $M = 64$, 128, 256): quality against the total bpp, index bits plus
  boundary frames.}
  \label{fig:supp_flf2v}
\end{figure*}

\begin{table*}[t]
  \centering\small
  \begin{adjustbox}{max width=\linewidth}\begin{tabular}{rcccccc}
    \toprule
     & \multicolumn{2}{c}{Bits of Ours vs GVCC + lex. code} & \multicolumn{4}{c}{Quality, GVCC $\rightarrow$ Ours} \\
    \cmidrule(lr){2-3}\cmidrule(lr){4-7}
    $M$ & whole file & indices & PSNR (dB) & MS-SSIM & LPIPS & DISTS \\
    \midrule
    64 & $-$8.7\% & $-$24.2\% & 31.48 $\rightarrow$ 31.64 & 0.9372 $\rightarrow$ 0.9392 & 0.0971 $\rightarrow$ 0.0919 & 0.0514 $\rightarrow$ 0.0537 \\
    128 & $-$14.5\% & $-$29.0\% & 31.78 $\rightarrow$ 31.94 & 0.9413 $\rightarrow$ 0.9431 & 0.0935 $\rightarrow$ 0.0867 & 0.0486 $\rightarrow$ 0.0492 \\
    256 & $-$22.2\% & $-$34.5\% & 32.06 $\rightarrow$ 32.20 & 0.9449 $\rightarrow$ 0.9463 & 0.0916 $\rightarrow$ 0.0826 & 0.0476 $\rightarrow$ 0.0459 \\
    \bottomrule
  \end{tabular}\end{adjustbox}
  \caption{GVCC-FLF2V at the same $M$ (UVG 720p, 7 whole sequences, 117 GOPs). Bits of Ours relative to GVCC + lexicographic code,
  for the whole file (boundary frames included) and for the indices alone. Quality of GVCC and of Ours.}
  \label{tab:supp_flf2v_m}
\end{table*}

\section{GVCC-FLF2V}
\label{sec:supp_flf2v}

The last two sections apply the method to other codebook codecs. Here we start with the FLF2V variant of GVCC.

\paragraph{Setting.}
In this variant, the first and last frames of each GOP are compressed with an image codec, and the frames in between are generated by
Wan2.1-FLF2V-14B~\cite{wan2025}, steered by atoms. Consecutive GOPs share a boundary frame. The bitstream thus has two parts: the index bits, on
which our method acts, and the boundary frames, which it does not change. We follow the protocol of the public GVCC script: UVG
downscaled to 720p, GOPs of 33 frames every 32 frames, and boundary frames compressed with
cheng2020-attn~\cite{cheng2020learned} at quality 4. As in GVCC, the rate is the sum of the index bits, read back from the real
bitstream, and of the bytes of the boundary frames: two in the first GOP and one in each following GOP. The bpp and the metrics
are computed per GOP of 33 frames, so the shared frame is counted in both GOPs.

\paragraph{Savings at the same $M$.}
At the same $M$ (Tab.~\ref{tab:supp_flf2v_m}), ours spends fewer bits than GVCC with the lexicographic code, and the quality is
equal or better: PSNR, MS-SSIM and LPIPS improve at every $M$, while DISTS is worse at small $M$ and better at large $M$. As in the
text-to-video variant, the saving grows with $M$ (Sec.~\ref{sec:supp_m_res}), and this is already visible on the indices alone.
On the whole file the saving is smaller and grows more, because of a second effect: the boundary frames cost the same in every row,
are more than half of the bitstream at small $M$, and are not changed by our method. As $M$ grows, the index bits weigh more and the
boundary frames less, so the saving on the whole file moves towards that on the indices. As in the paper, our code alone saves little
and the rate-aware selection brings most of the saving (Tab.~\ref{tab:supp_flf2v_bd}).

\begin{table}[t]
  \centering\footnotesize
  \setlength{\tabcolsep}{3pt}
  \begin{adjustbox}{max width=\linewidth}\begin{tabular}{llcccc}
    \toprule
    Codec & Reference & PSNR & MS-SSIM$^\ast$ & LPIPS$^\dagger$ & DISTS$^\ddagger$ \\
    \midrule
    GVCC + lex. code & GVCC & $-$23.9 & $-$23.6 & $-$23.7 & $-$22.2 \\
    Ours without selection & GVCC + lex. code & $-$5.4 & $-$5.3 & $-$5.4 & $-$5.0 \\
    Ours & GVCC + lex. code & $-$27.3 & $-$22.6 & $-$22.8 & $-$11.5 \\
    Ours & GVCC & $-$46.2 & $-$41.4 & $-$40.0 & $-$29.9 \\
    \bottomrule
  \end{tabular}\end{adjustbox}
  \caption{BD-rates (\%) on GVCC-FLF2V (UVG 720p, 7 whole sequences, $M = 64$, 128, 256, whole file). Each row: bits of Codec
  relative to Reference at the same quality; negative means fewer bits. In the last two rows, $^\ast$six and $^\dagger$five
  sequences have a common quality interval, and $^\ddagger$DISTS is less reliable, since its curves overlap little.}
  \label{tab:supp_flf2v_bd}
\end{table}

\begin{figure*}[!t]
  \centering
  \includegraphics[width=\textwidth]{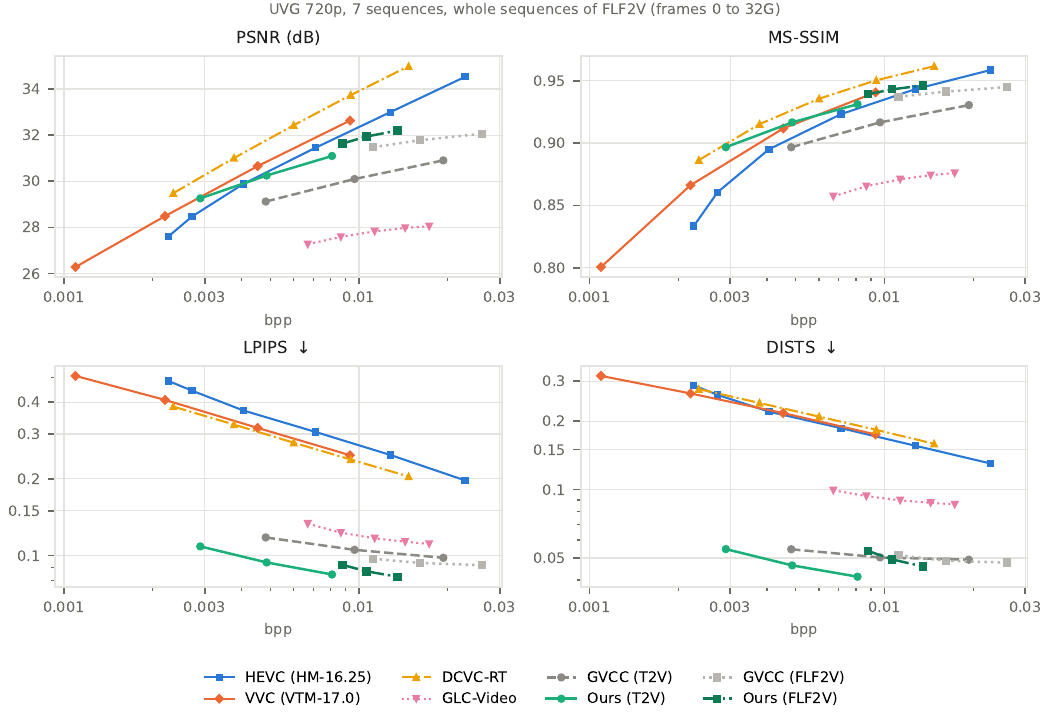}
  \caption{GVCC-FLF2V and ours against the baselines and against the text-to-video variant (UVG 720p, 7 whole sequences). The
  baselines are cut from their per-frame results to the frames that FLF2V covers, 0 to $32G$ with $G$ GOPs. For all of them, the bpp
  is computed over these $32G + 1$ distinct frames, so FLF2V has about 3\% more bpp than with the counting of GVCC, in favour of the
  baselines. GVCC (T2V) and Ours (T2V): the curves of Sec.~\ref{sec:supp_720p}, on GOPs of 33 frames.}
  \label{fig:supp_flf2v_baselines}
\end{figure*}

\paragraph{Curves and BD-rates.}
Fig.~\ref{fig:supp_flf2v} and Tab.~\ref{tab:supp_flf2v_bd} give the curves and the BD-rates on the whole sequences, and
Fig.~\ref{fig:supp_flf2v_baselines} places GVCC-FLF2V and ours among the baselines and next to the text-to-video variant: FLF2V
reaches a higher PSNR at a higher rate, and ours moves its curve to lower rates. The BD-rates over GVCC with the lexicographic code
are much larger than the savings at the same $M$, because they add the quality gain to the bit saving, and here the curves of
GVCC-FLF2V are flat (Fig.~\ref{fig:supp_flf2v}): the boundary frames cost the same at every $M$ and carry much of the quality, so
doubling $M$ raises the PSNR and the rate much less than in the text-to-video variant (Fig.~\ref{fig:supp_flf2v_baselines}), and a
small quality gain is worth a large saving of bits. Since the quality intervals of the two curves overlap little on most
sequences, the BD-rate is less reliable than the comparison at the same $M$.

\paragraph{Boundary frames as reference.}
The decoder has the boundary frames before it starts a GOP, so they could serve as a reference for the prediction where ours is
missing, at the first coded step. In a first test, they help a little at the first step, while using them at every step is worse
than the earlier estimates. We keep the method of the paper unchanged and leave this use of the boundary frames to future work.

\section{Image compression: Turbo-DDCM with FLUX}
\label{sec:supp_flux}

Our method is not specific to video. As a last test, we apply it to Turbo-DDCM~\cite{vaisman2026turbo} with the image model
FLUX.1-dev~\cite{flux2024}. As Sec.~6 of the paper anticipates, the transfer needed one adaptation: the rate-aware selection is
applied only in the first half of the coded steps.

\begin{table}[!htb]
  \centering\small
  \setlength{\tabcolsep}{4pt}
  \begin{adjustbox}{max width=\linewidth}\begin{tabular}{lcccc}
    \toprule
    BD-rate (\%) & PSNR & MS-SSIM & LPIPS & FID \\
    \midrule
    DIV2K, 100 images & $-$14.09 (100) & $-$11.21 (100) & $-$10.52 (96) & $-$7.98 \\
    DIV2K, 64 unseen & $-$14.19 & $-$11.17 & $-$10.72 (63) & $-$5.52 \\
    Tecnick, 100 images & $-$14.29 & $-$11.99 & $-$11.16 (96) & $-$3.42 \\
    \bottomrule
  \end{tabular}\end{adjustbox}
  \caption{BD-rates of Ours against the base (Turbo-DDCM with FLUX.1-dev) over $M = 100$--300. PSNR, MS-SSIM and LPIPS: per
  image, with the number of images in favour in parentheses. FID: one BD-rate per set, from the FID of the set on
  $256 \times 256$ patches at each $M$. DIV2K, 64 unseen: the images not used for the choices on FLUX.}
  \label{tab:supp_flux_bd}
\end{table}

\begin{figure*}[!t]
  \centering
  \includegraphics[width=\textwidth]{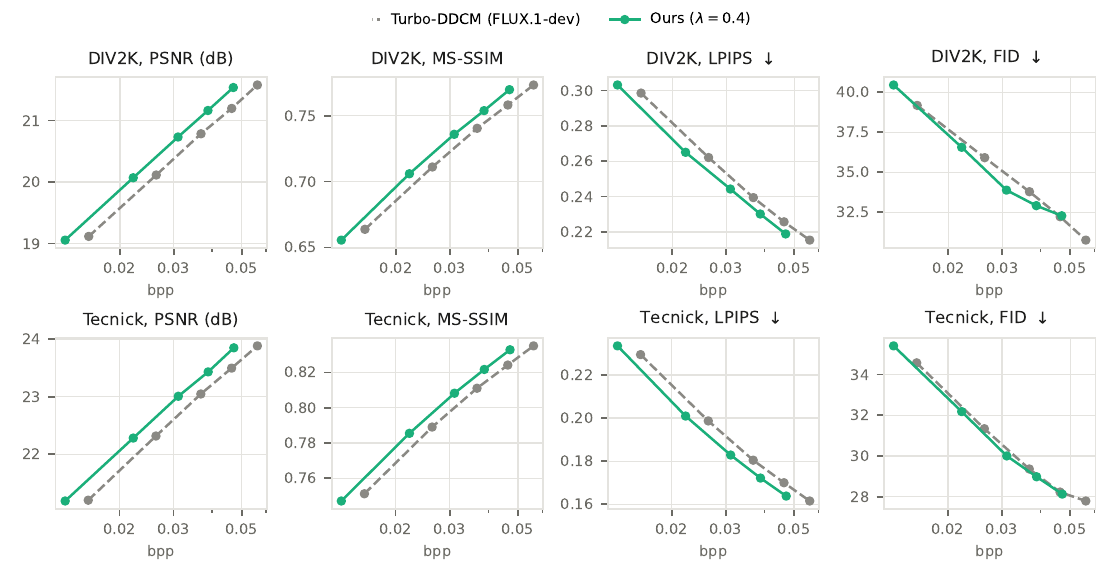}
  \caption{Turbo-DDCM with FLUX.1-dev (base) and Ours ($\lambda = 0.4$, window of 0.5), $M = 100$--300, on DIV2K (top) and
  Tecnick (bottom), 100 images each. FID on $256 \times 256$ patches.}
  \label{fig:supp_flux}
\end{figure*}

\paragraph{Configuration.}
The base is Turbo-DDCM with FLUX.1-dev, sampled as FLUX itself is: 30 timesteps uniform in $t$, shifted towards high noise. We use
the shift of SD3 at $1024 \times 1024$ ($\alpha = 3$)~\cite{esser2024scaling}, which is close to that of the released scheduler
of FLUX.1-dev at this resolution (about 3.2)~\cite{flux2024}. Turbo-DDCM instead runs FLUX on the timestep list it uses for Stable
Diffusion~\cite{rombach2022ldm}, without the shift, and in our tests the quality of FLUX drops sharply with that list. Ours uses the reference and $\lambda = 0.4$ of the paper, with one change: the rate-aware selection runs only in the first half of the steps that carry bits (a window of 0.5), and in the other steps the atoms are those of Turbo-DDCM. We test $M$ from 100 to 300 on the 100 validation images of
DIV2K~\cite{agustsson2017ntire} and on 100 images of Tecnick~\cite{asuni2014testimages}, with the central square of each image
resized to $1024 \times 1024$ and 30 timesteps. The choices on FLUX used images of Kodak~\cite{kodak} and 36 of the DIV2K images; the other 64
DIV2K images were never used for them. The rates are computed with the ideal code length.

\paragraph{Why a window.}
In the first steps, the prediction is accurate ($|\rho|$ goes from 0.9 to about 0.1) and the selection removes a large share of the
bits of the step. In the central steps $|\rho|$ is small and the saving is negligible, and in the last quarter the selection worsens
MS-SSIM, LPIPS and FID. A window keeps the first part and drops the rest. On 60 images of Kodak and DIV2K, relative to the selection
at every step, a window of 0.5 improves MS-SSIM and LPIPS at the cost of PSNR, while without a window the FID becomes worse than that
of the base. A longer window of 0.75 improves PSNR and worsens MS-SSIM, with no significant difference in LPIPS and FID, so we keep
0.5. We also keep $\lambda = 0.4$, the value of the paper: among the values we tried, it is the best or equal on the structural and
perceptual metrics.

\begin{figure*}[t]
  \centering
  \includegraphics[width=\textwidth]{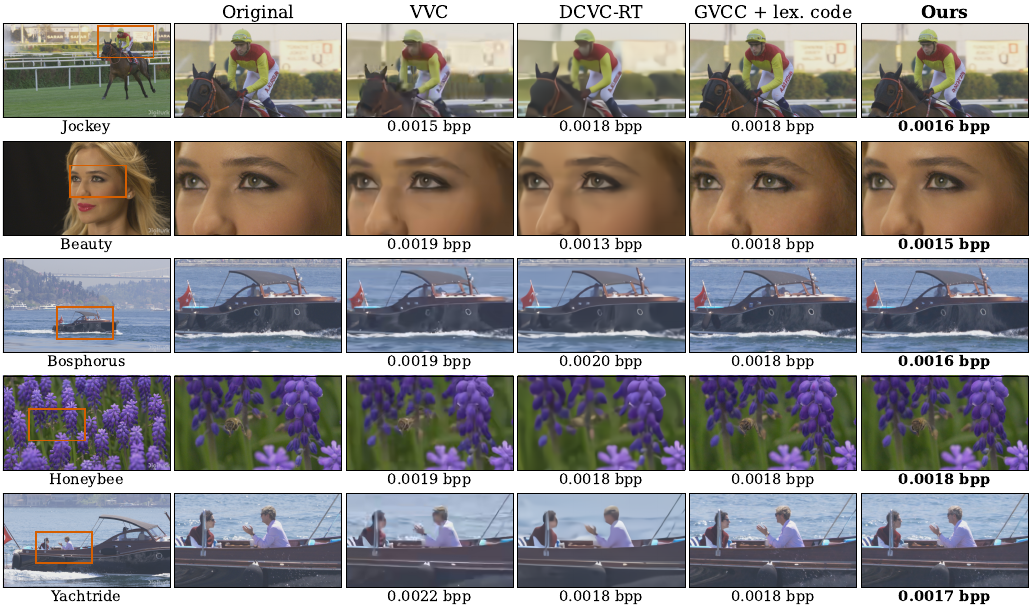}
    \caption{Crops of frame 49 (the 17th frame of the second GOP) of five UVG sequences at 1080p. GVCC + lexicographic code and Ours
at the same $M = 80$; VVC and DCVC-RT at the operating point whose rate is closest to ours. Under each crop: the bpp of the whole
sequence. Left: the whole original frame and the cropped area.}
  \label{fig:supp_qualitative}
\end{figure*}

\paragraph{No window on video.}
The window is specific to FLUX. On the video codec the selection runs at every step, and a window does not pay there. We restricted
it to the first half or to the first three quarters of the steps with a prediction, keeping the atoms of GVCC afterwards (UVG
1080p, $M = 100$ and 128, GOPs 1--3 of the 7 sequences). In both cases, relative to the selection at every step, the codec spends
about 2\% more bits and the quality drops in PSNR and LPIPS; with the shorter window, the PSNR falls even below that of Ours
without selection. On video, the selection in the last steps thus saves bits and improves the quality, whereas on FLUX it worsens
MS-SSIM, LPIPS and FID.
A possible reason is the reference. The selection gives up atoms that are well aligned with the residual in favour of atoms that
are cheaper according to the reference, and this exchange pays only if the reference is reliable: otherwise the bits saved are few
and the alignment lost costs much quality. We use the same reference in all the steps and did not look for one suited to the last
steps of FLUX, where it may be less reliable; on video it seems adequate also in these steps. The window would then be a way to
avoid the steps in which the reference is not good enough, rather than a property of FLUX, and a reference designed for them could
make it unnecessary.

\paragraph{Results.}
Tab.~\ref{tab:supp_flux_bd} and Fig.~\ref{fig:supp_flux} compare Ours with the base over $M = 100$--300. Ours needs fewer bits at the
same quality on all four metrics, most of all in PSNR and least in FID. On the 64 DIV2K images never used for the choices, the
savings in PSNR, MS-SSIM and LPIPS are the same as on the full set, so the choices made on FLUX do not drive the result. As on
video, most of the saving comes from the selection, since our code alone, without selection, saves much less.

\begin{figure*}[t]
  \centering
  \setlength{\tabcolsep}{1pt}
  \renewcommand{\arraystretch}{0.9}
  \begin{tabular}{ccc}
    Original & GVCC-FLF2V + lexicographic code, $M = 128$ & \textbf{Ours}, $M = 128$ \\
    \includegraphics[width=0.25\textwidth]{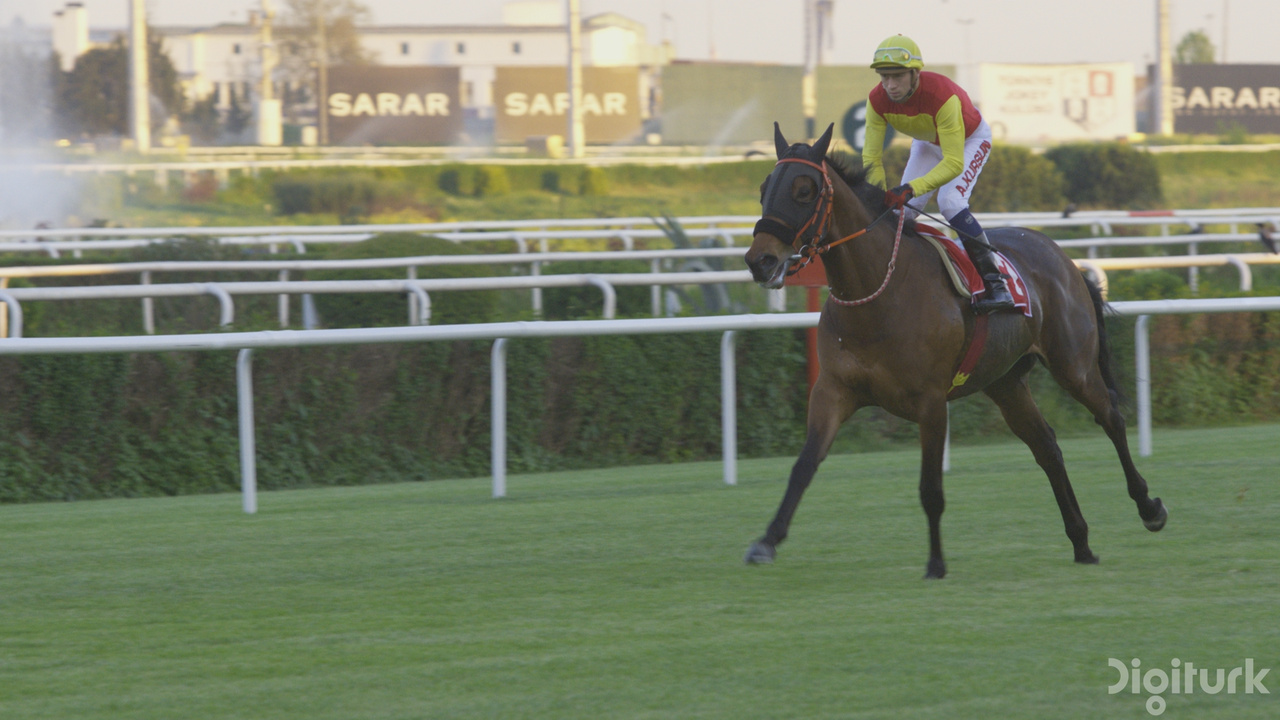} &
    \includegraphics[width=0.25\textwidth]{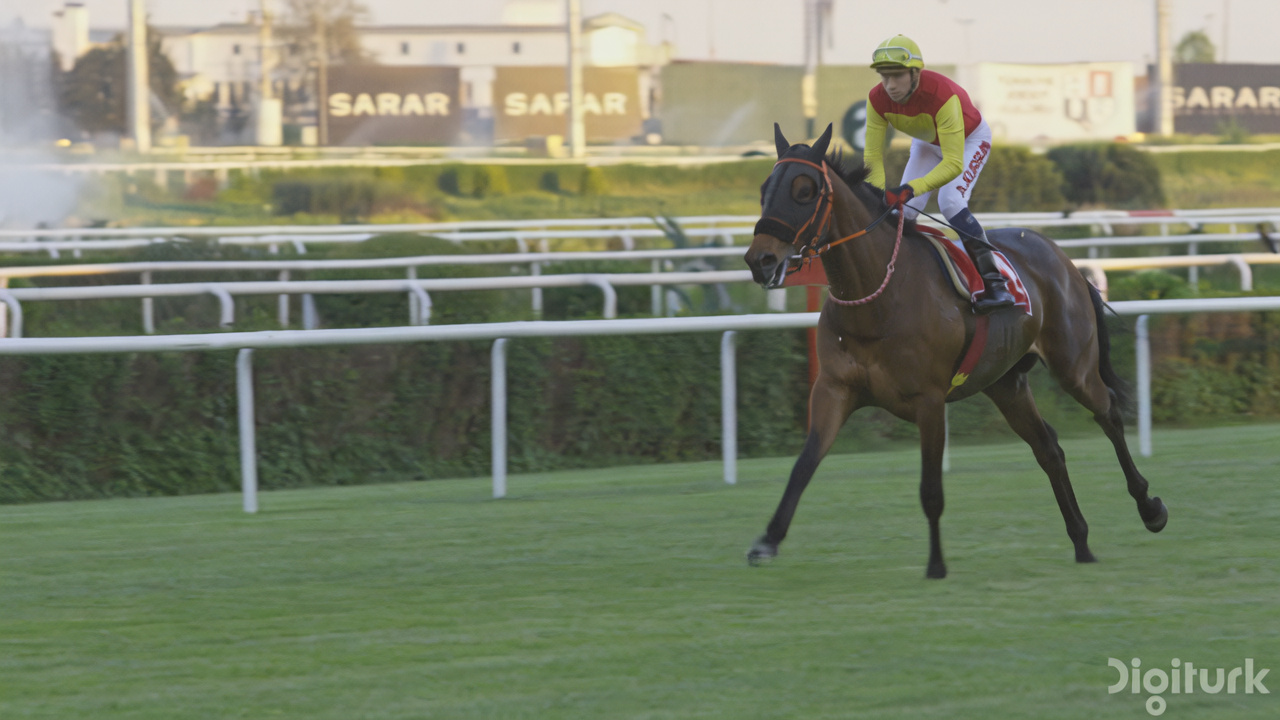} &
    \includegraphics[width=0.25\textwidth]{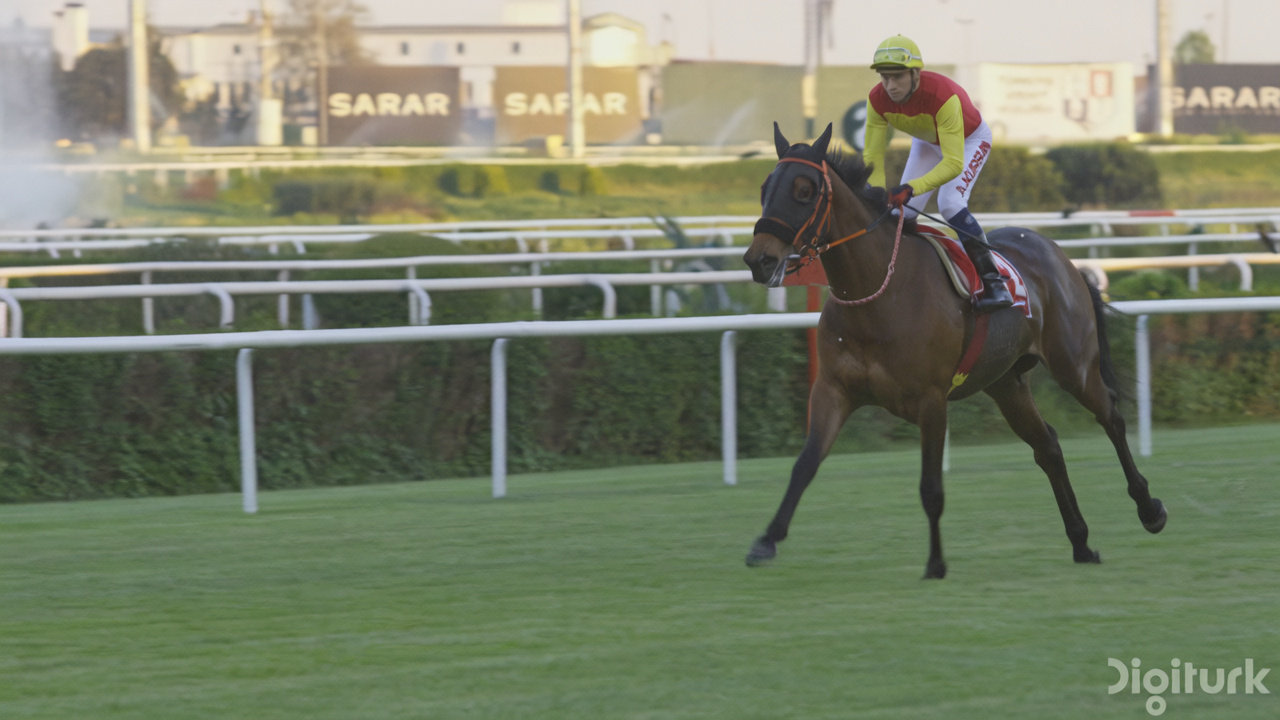} \\
    Jockey & 0.0092 bpp & \textbf{0.0074 bpp} \\[2pt]
    \includegraphics[width=0.25\textwidth]{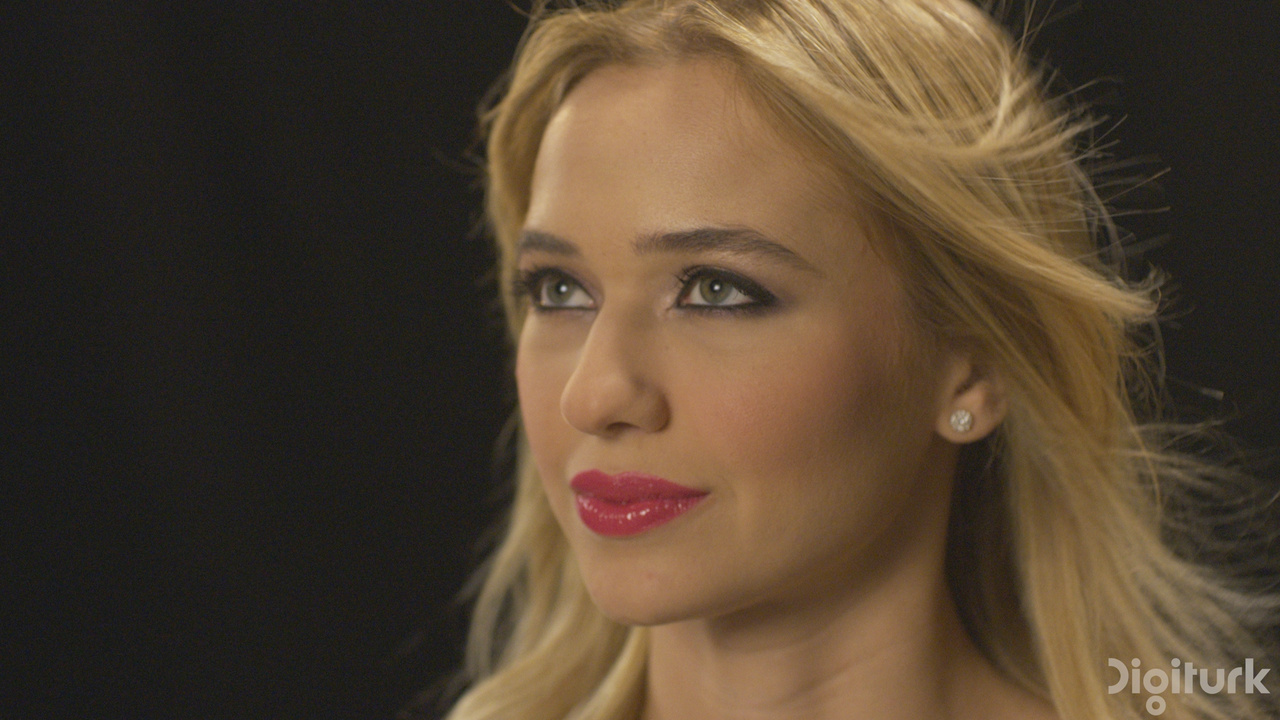} &
    \includegraphics[width=0.25\textwidth]{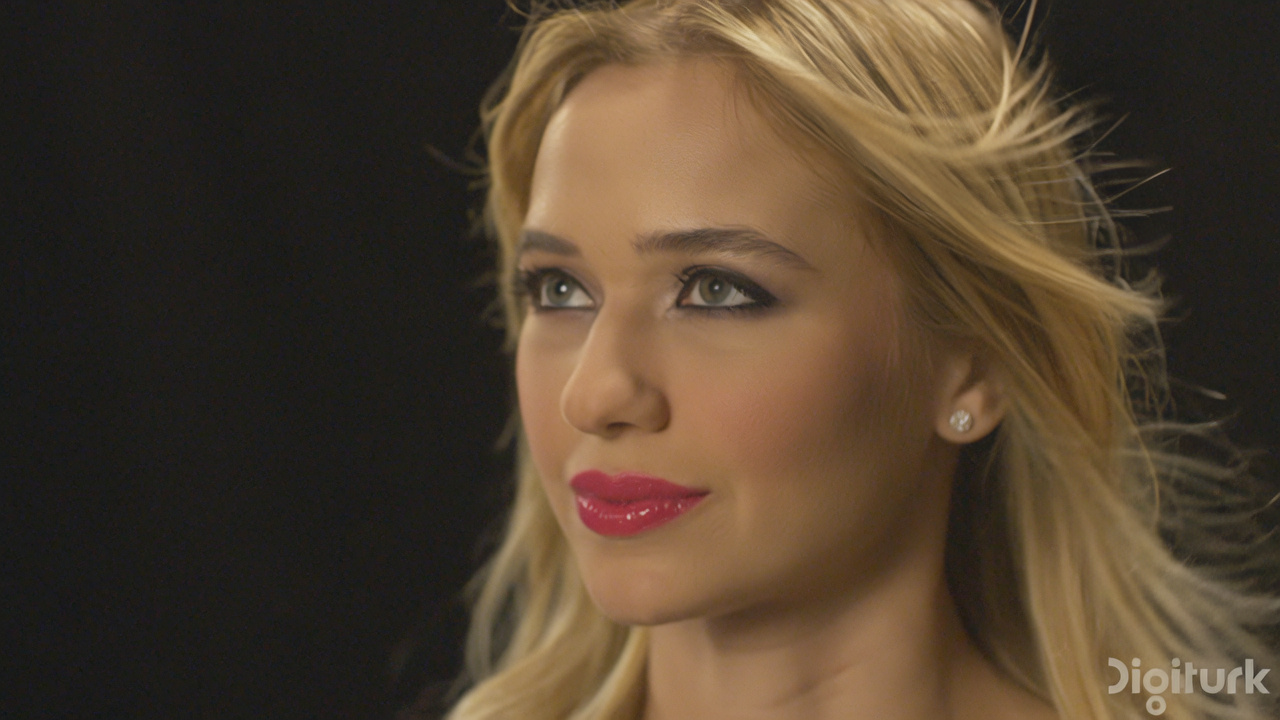} &
    \includegraphics[width=0.25\textwidth]{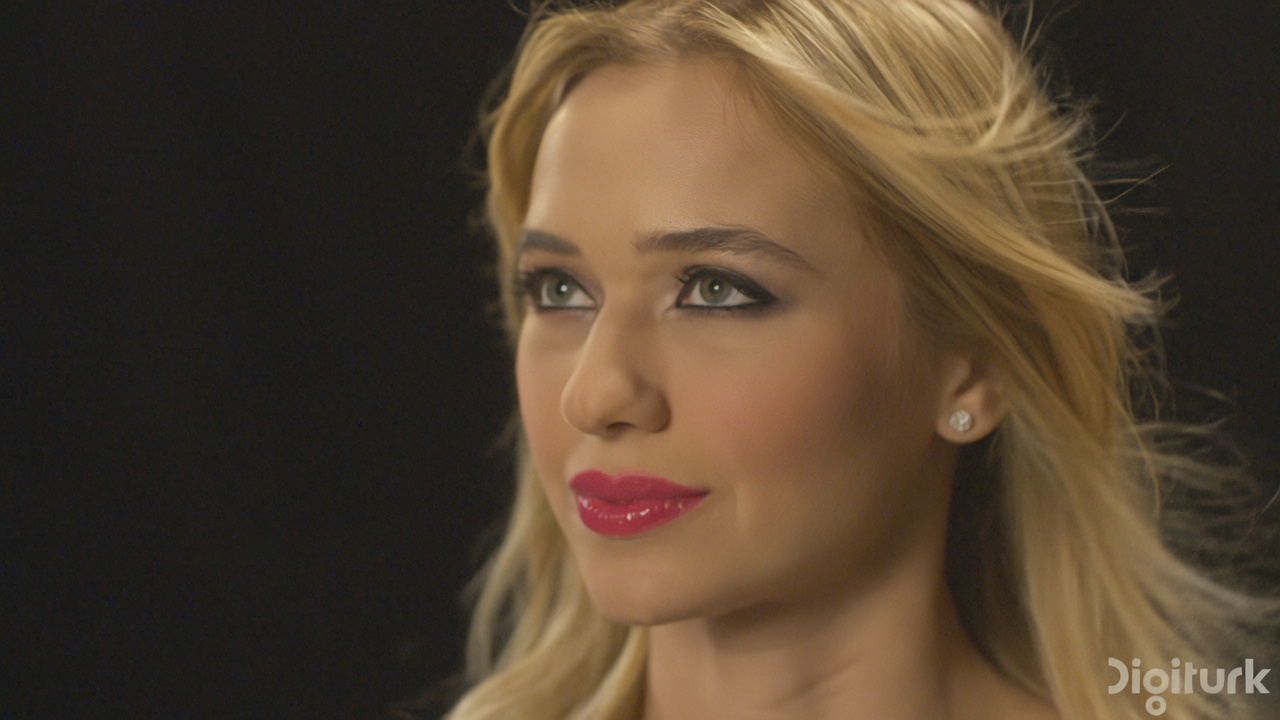} \\
    Beauty & 0.0080 bpp & \textbf{0.0062 bpp} \\[2pt]
    \includegraphics[width=0.25\textwidth]{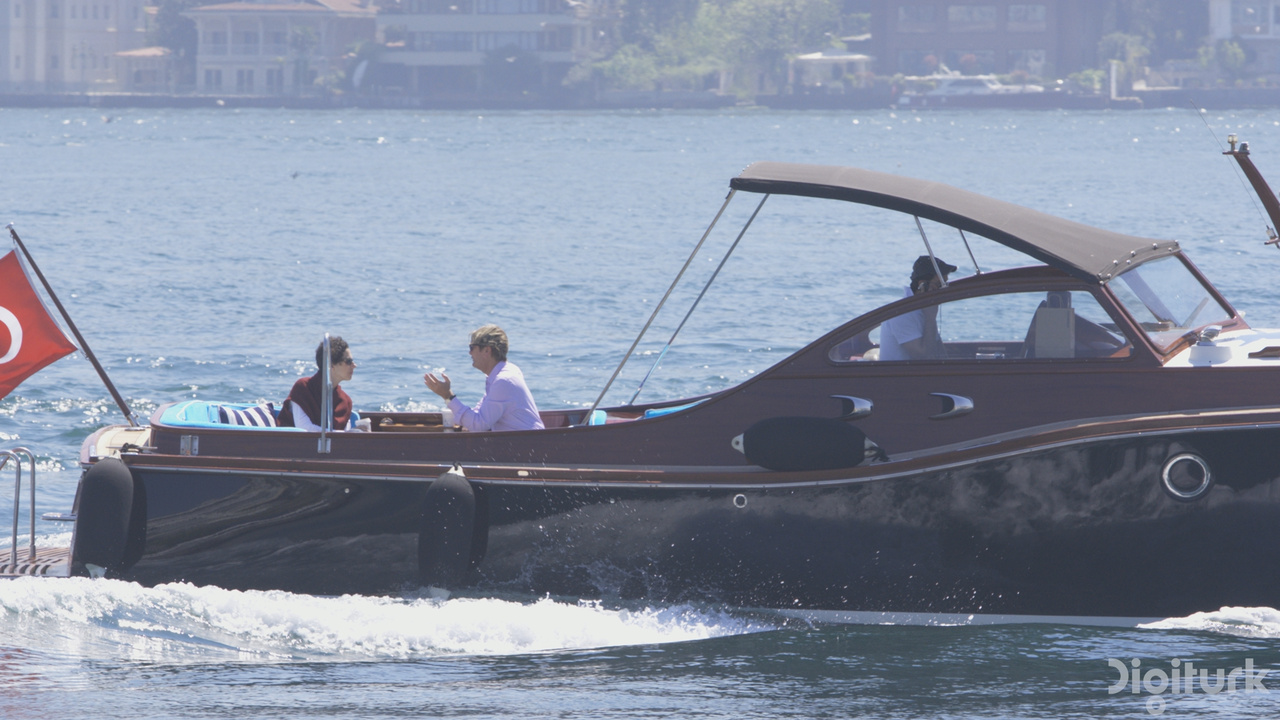} &
    \includegraphics[width=0.25\textwidth]{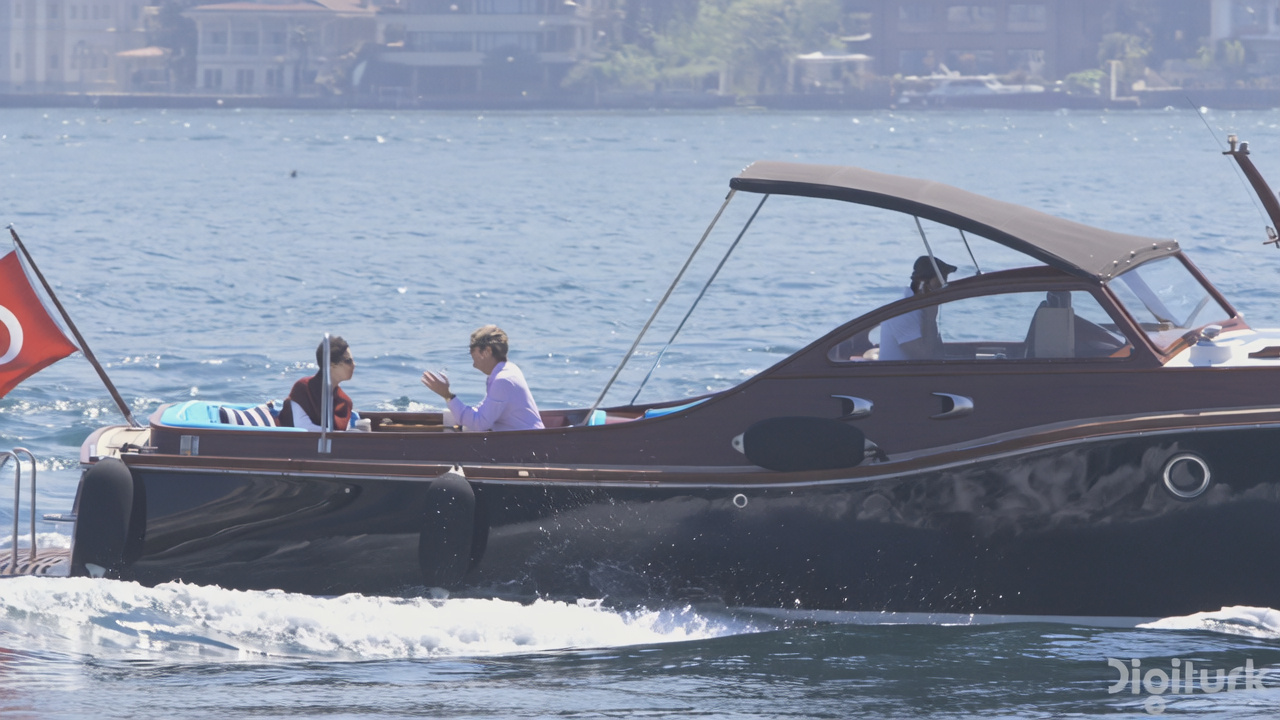} &
    \includegraphics[width=0.25\textwidth]{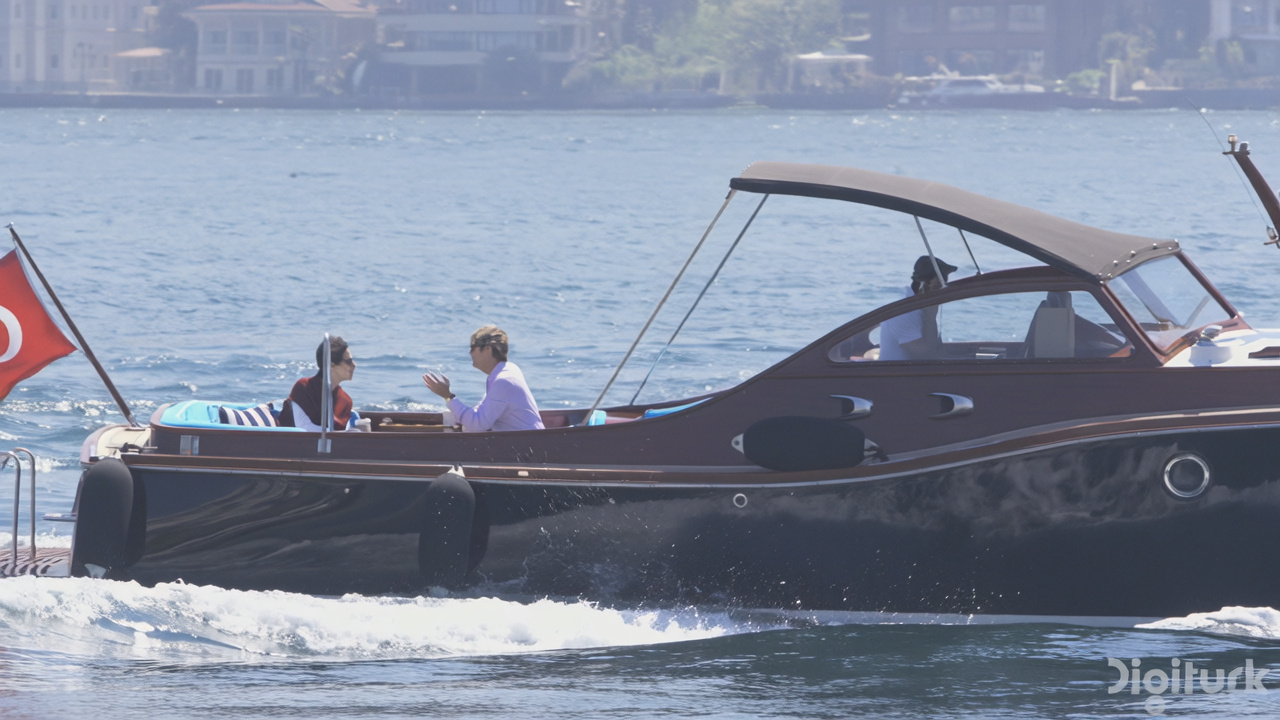} \\
    YachtRide & 0.0134 bpp & \textbf{0.0118 bpp} \\[2pt]
  \end{tabular}
  \caption{GVCC-FLF2V + lexicographic code, which decodes the video of GVCC-FLF2V, and Ours at the same $M = 128$:
  frame 48 (counting from 0; frame 17 of GOP 2) of three UVG sequences at 720p, whole frames at full
  resolution (zoom in to see the details). Under each frame: the bpp of the whole sequence with the counting of GVCC (index bits
  and boundary frames).}
  \label{fig:supp_flf2v_frames}
\end{figure*}

\section{Visual comparison}
\label{sec:supp_visual}

\begin{figure*}[!t]
  \centering
  \setlength{\tabcolsep}{1pt}
  \renewcommand{\arraystretch}{0.9}
  \begin{tabular}{ccccc}
     & DIV2K 0880 & DIV2K 0888 & DIV2K 0823 & Tecnick 080 \\
    \rotatebox{90}{\makebox[0.238\textwidth][c]{Original}} &
    \includegraphics[width=0.238\textwidth]{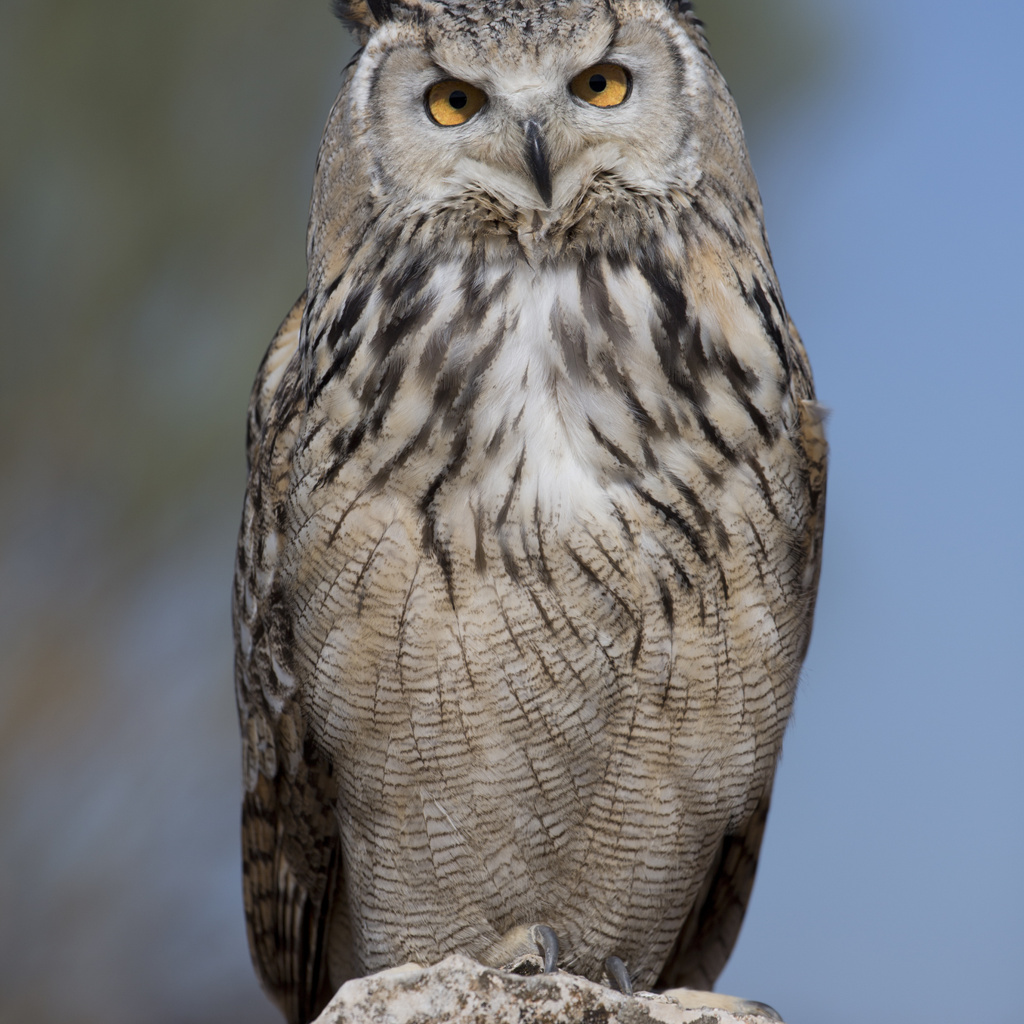} &
    \includegraphics[width=0.238\textwidth]{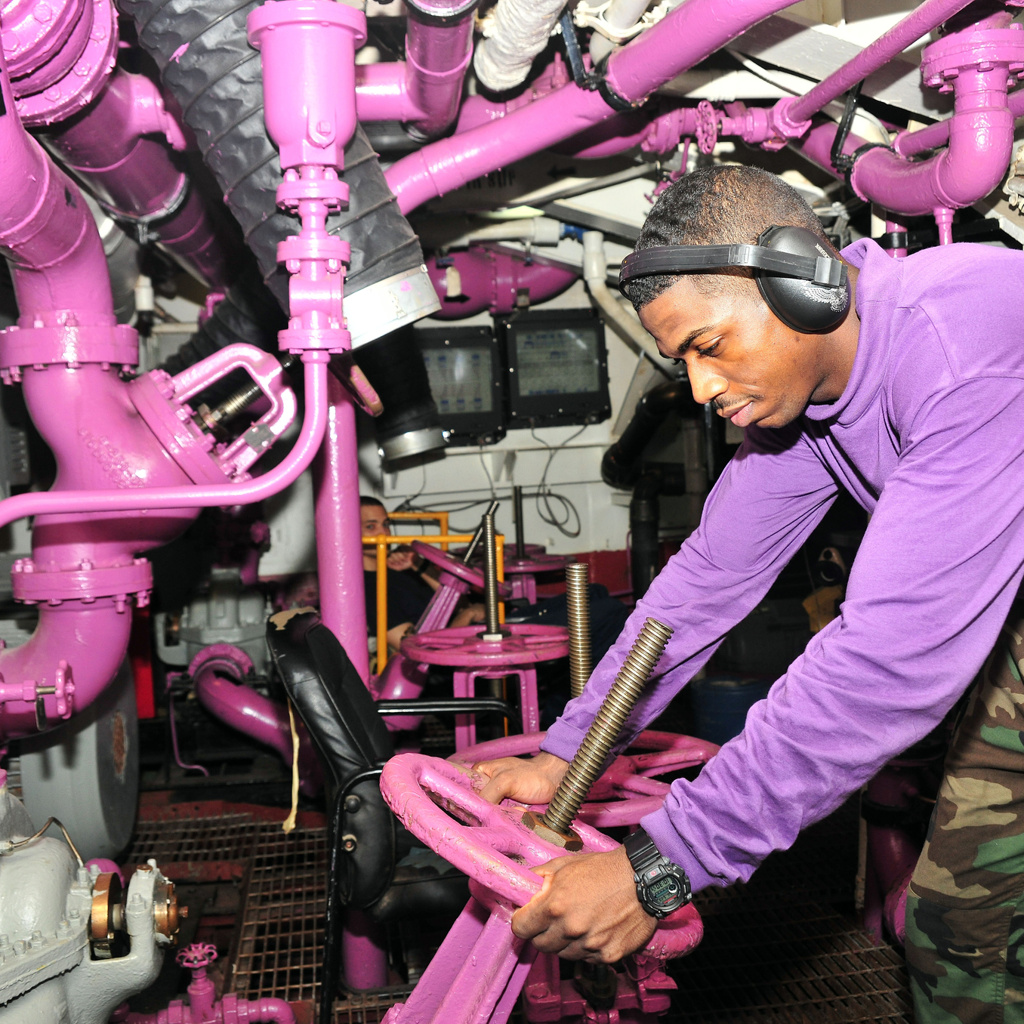} &
    \includegraphics[width=0.238\textwidth]{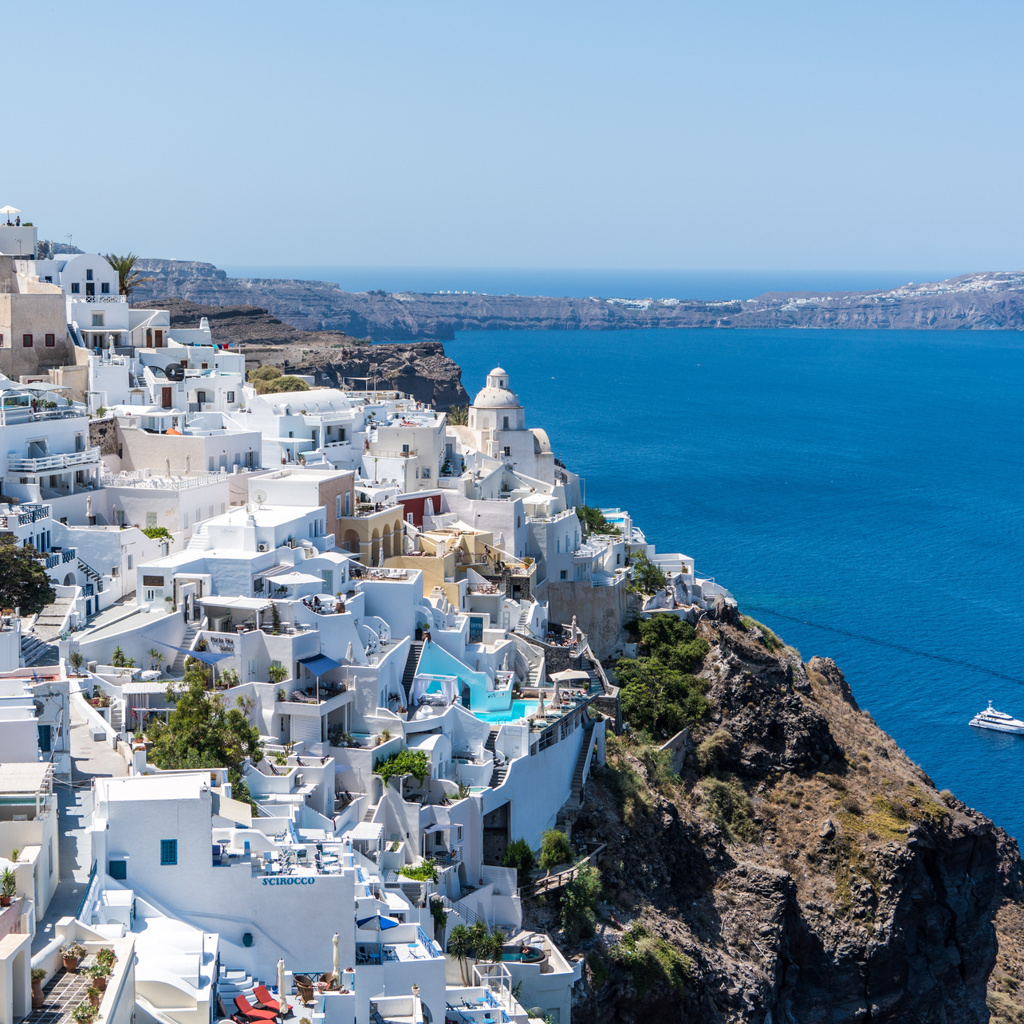} &
    \includegraphics[width=0.238\textwidth]{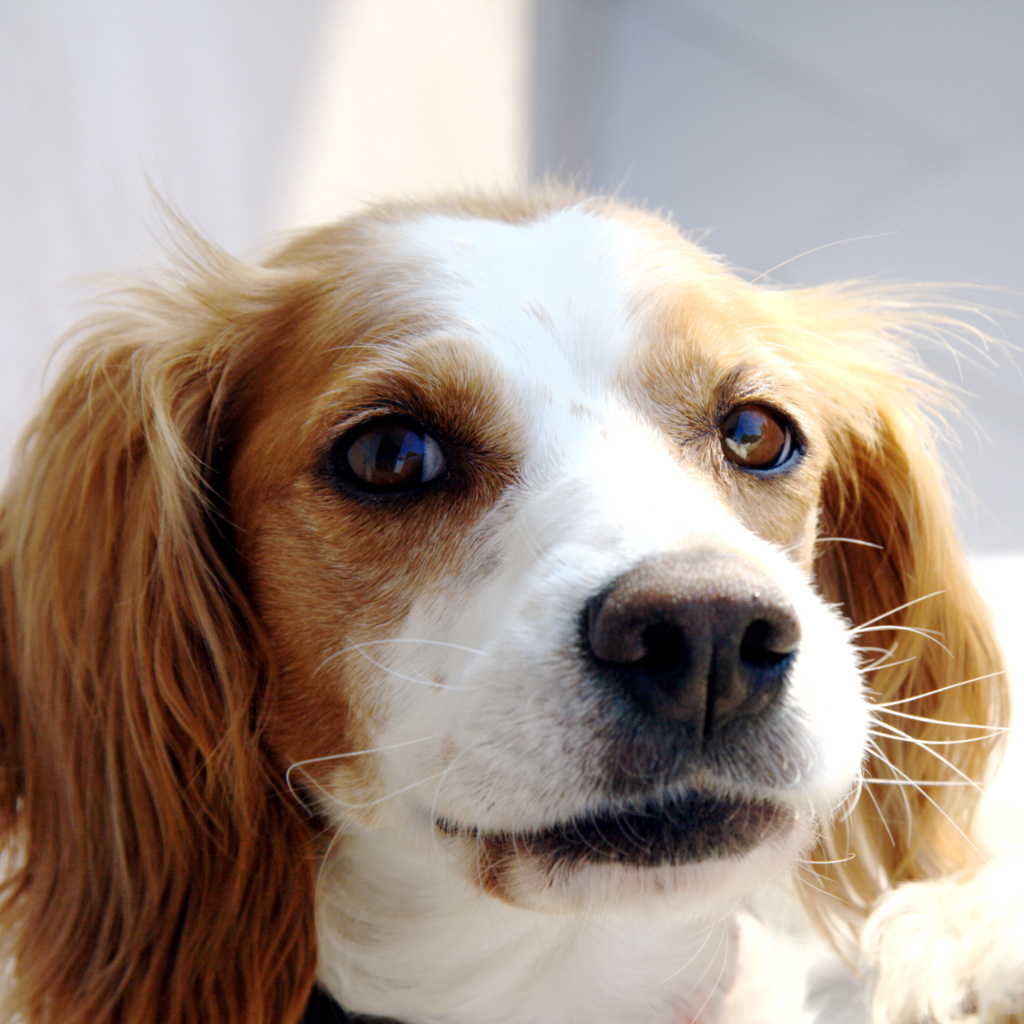} \\
    \rotatebox{90}{\makebox[0.238\textwidth][c]{Turbo-DDCM, $M = 100$}} &
    \includegraphics[width=0.238\textwidth]{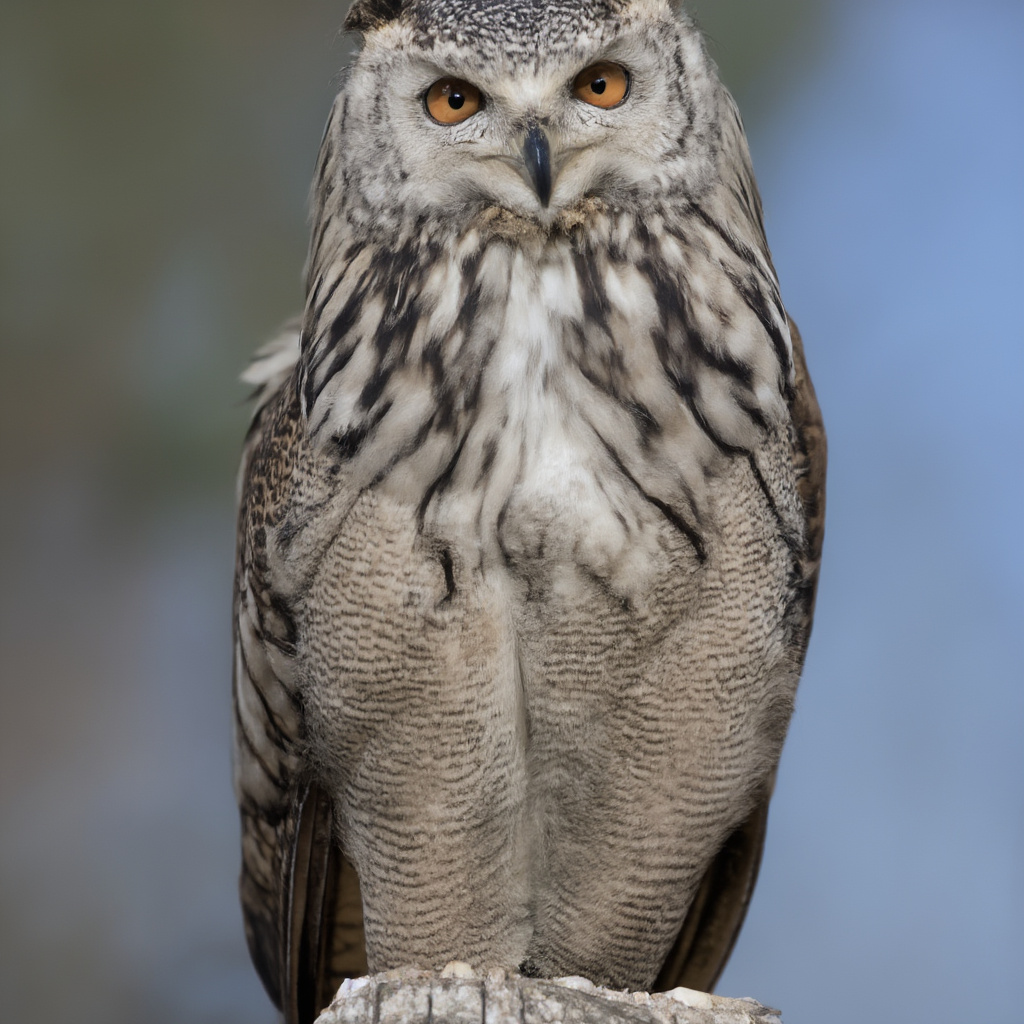} &
    \includegraphics[width=0.238\textwidth]{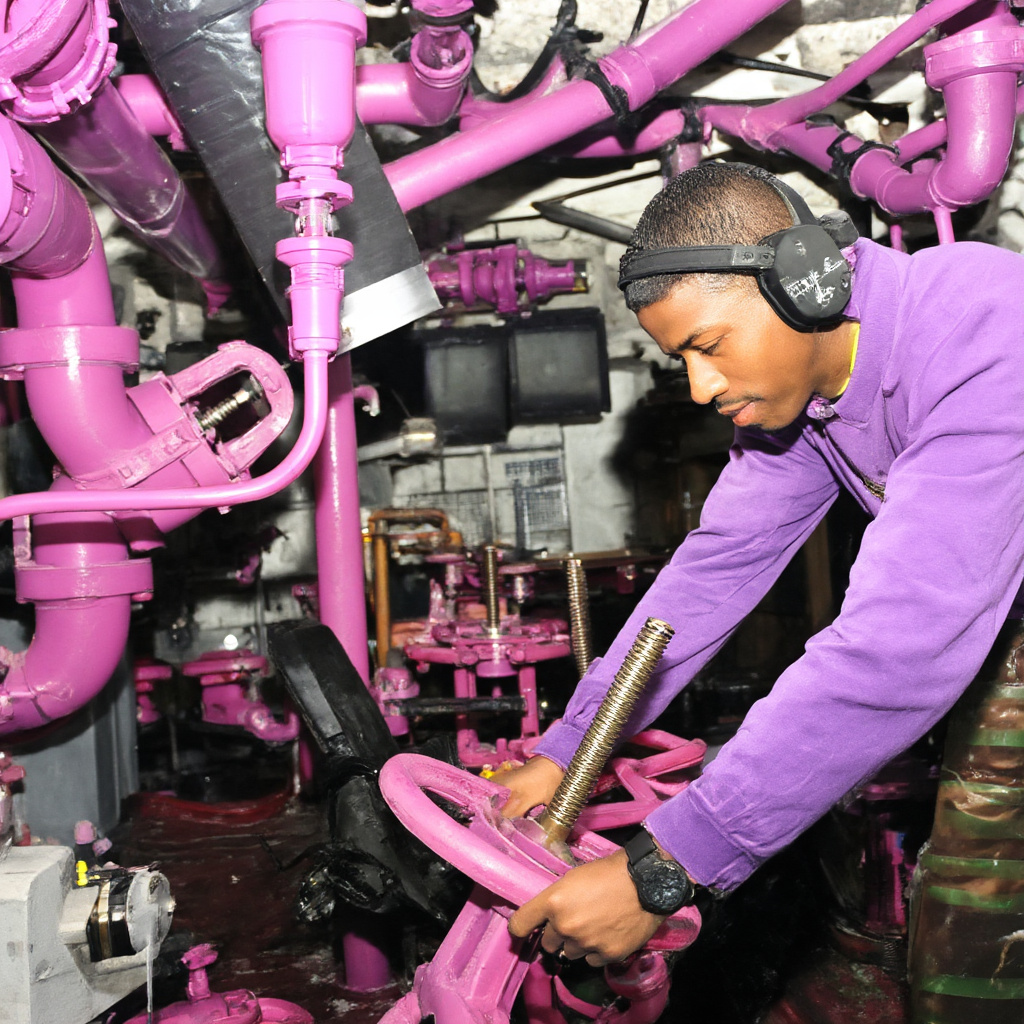} &
    \includegraphics[width=0.238\textwidth]{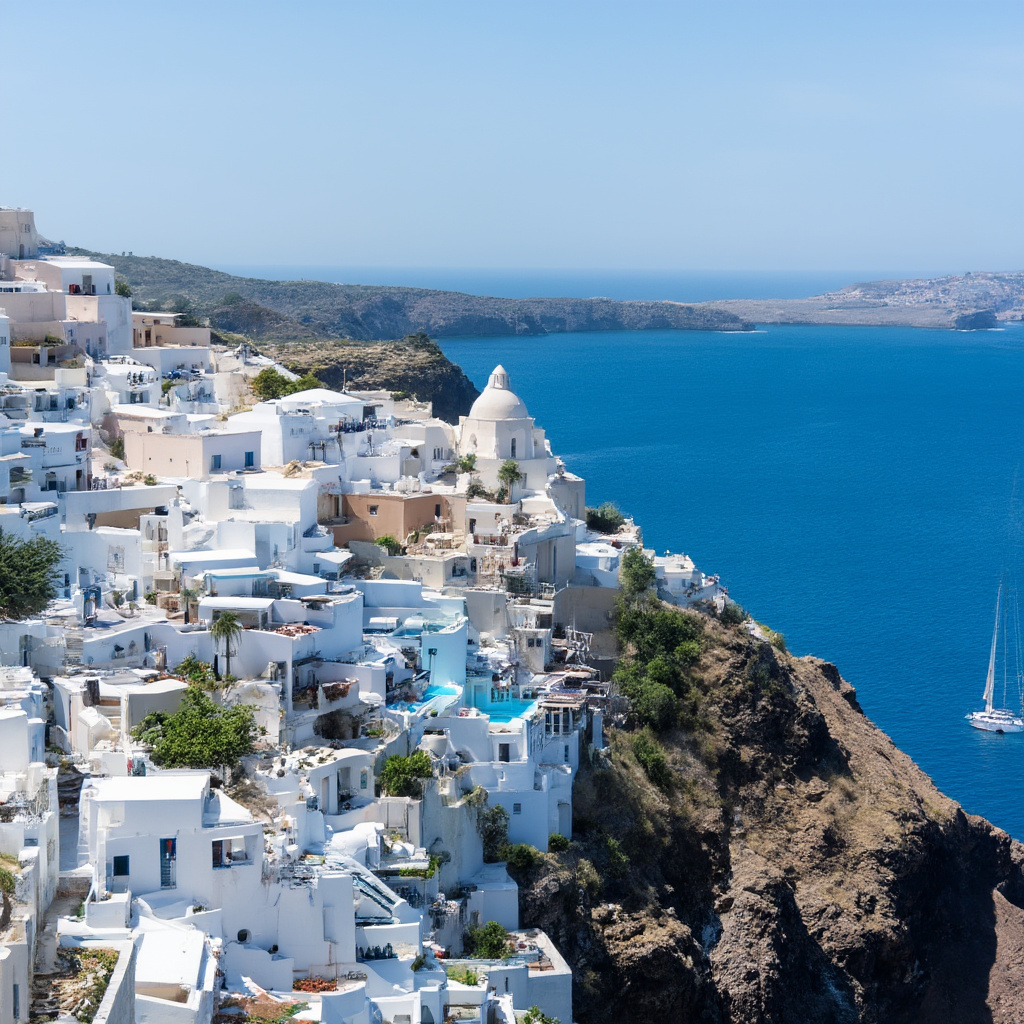} &
    \includegraphics[width=0.238\textwidth]{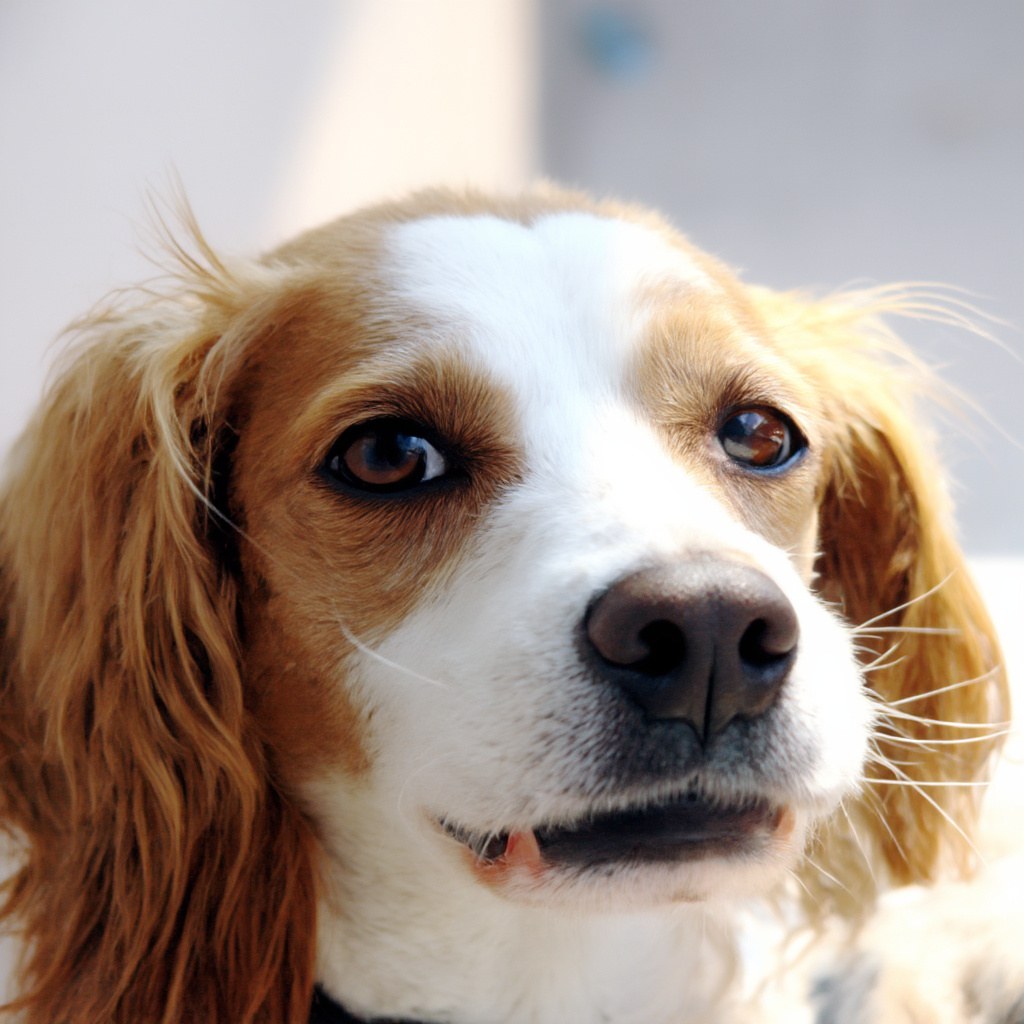} \\
     & 0.0158 bpp & 0.0158 bpp & 0.0158 bpp & 0.0158 bpp \\[2pt]
    \rotatebox{90}{\makebox[0.238\textwidth][c]{\textbf{Ours}, $M = 100$}} &
    \includegraphics[width=0.238\textwidth]{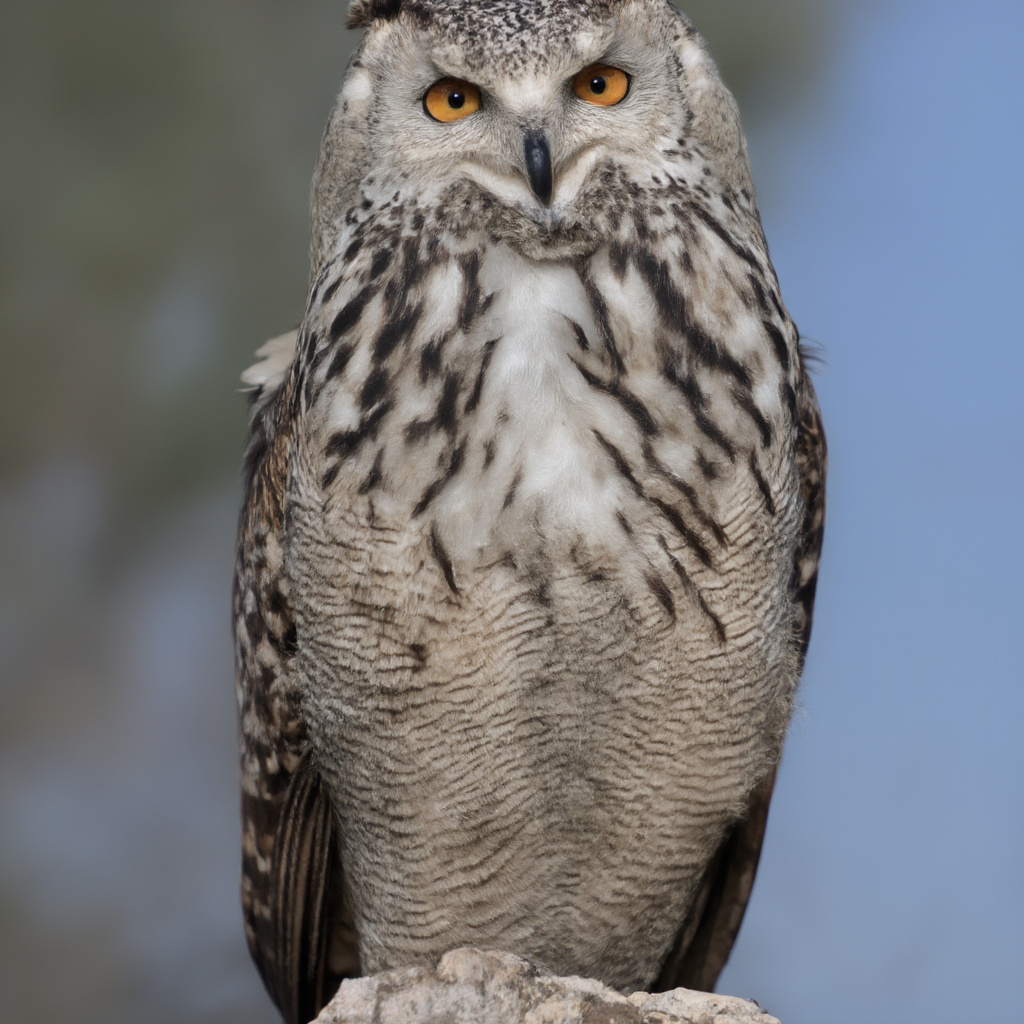} &
    \includegraphics[width=0.238\textwidth]{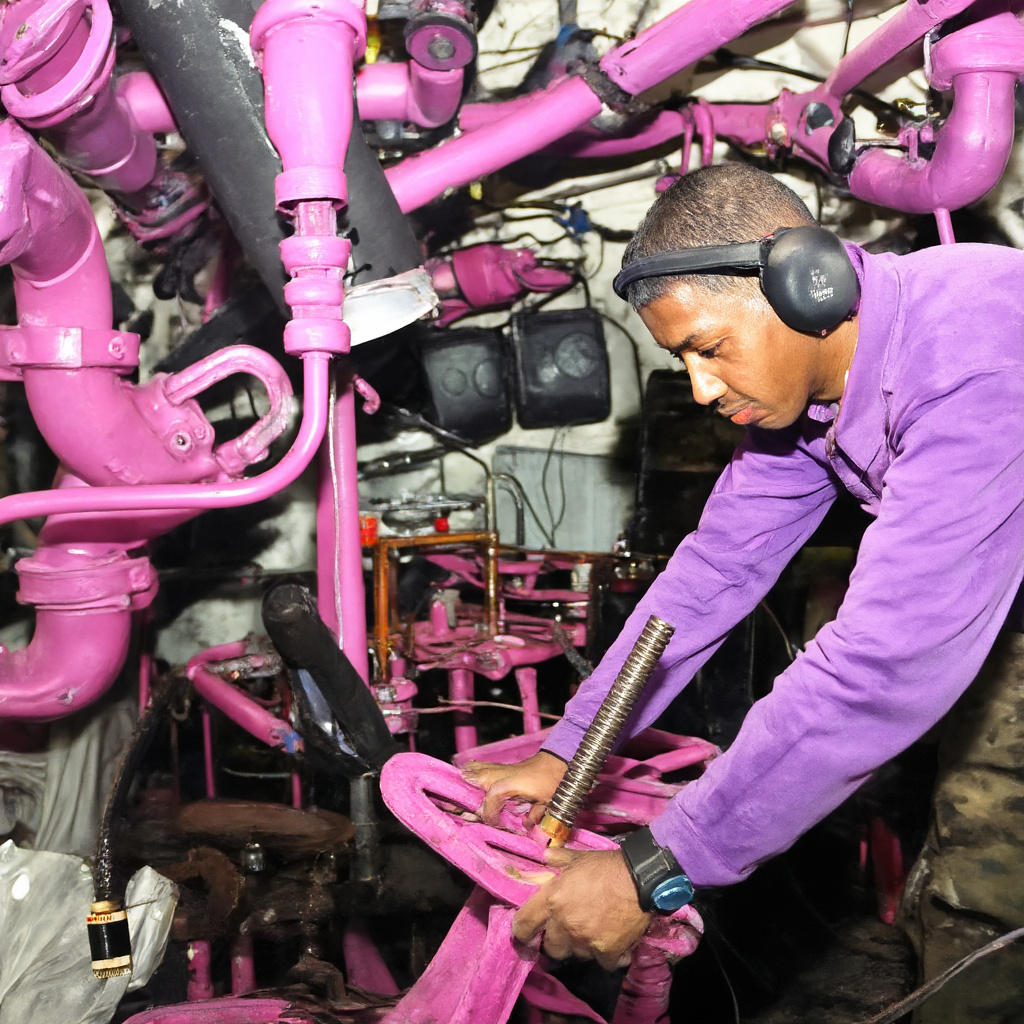} &
    \includegraphics[width=0.238\textwidth]{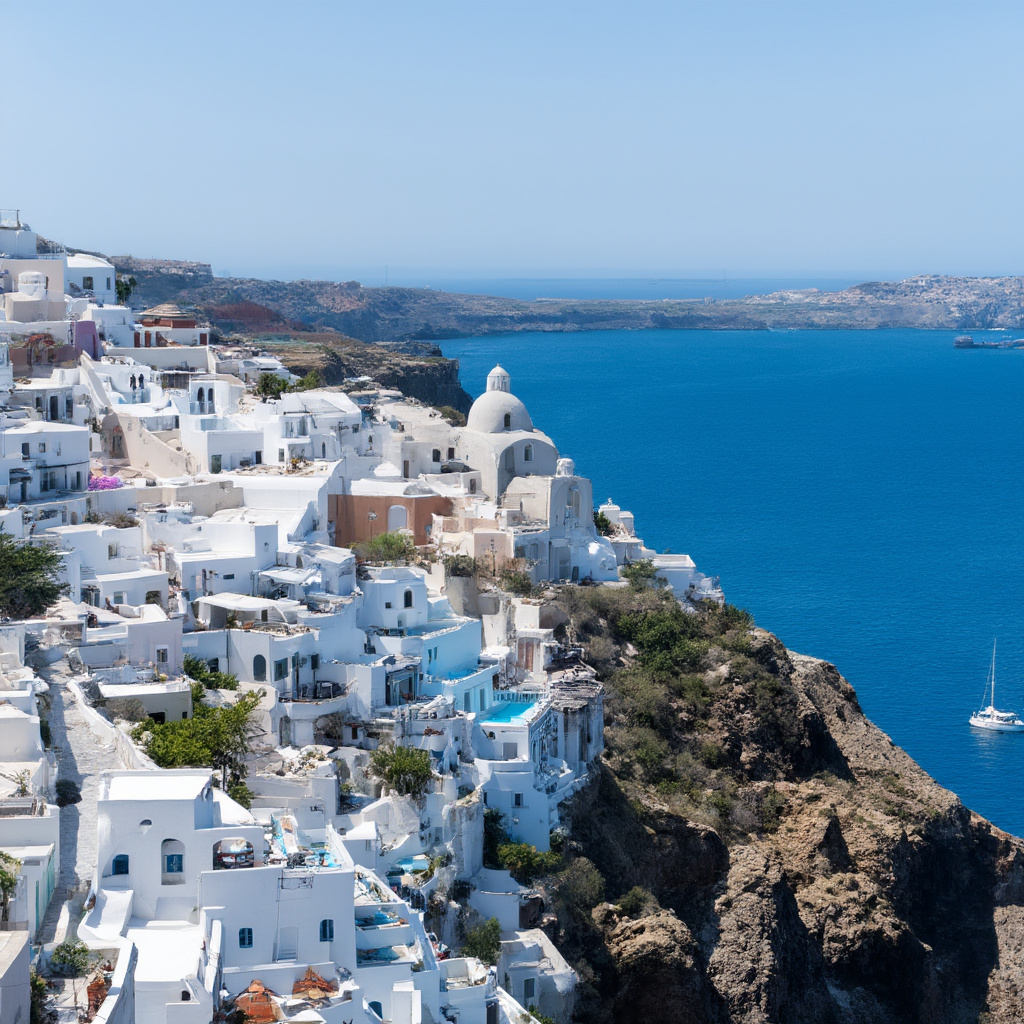} &
    \includegraphics[width=0.238\textwidth]{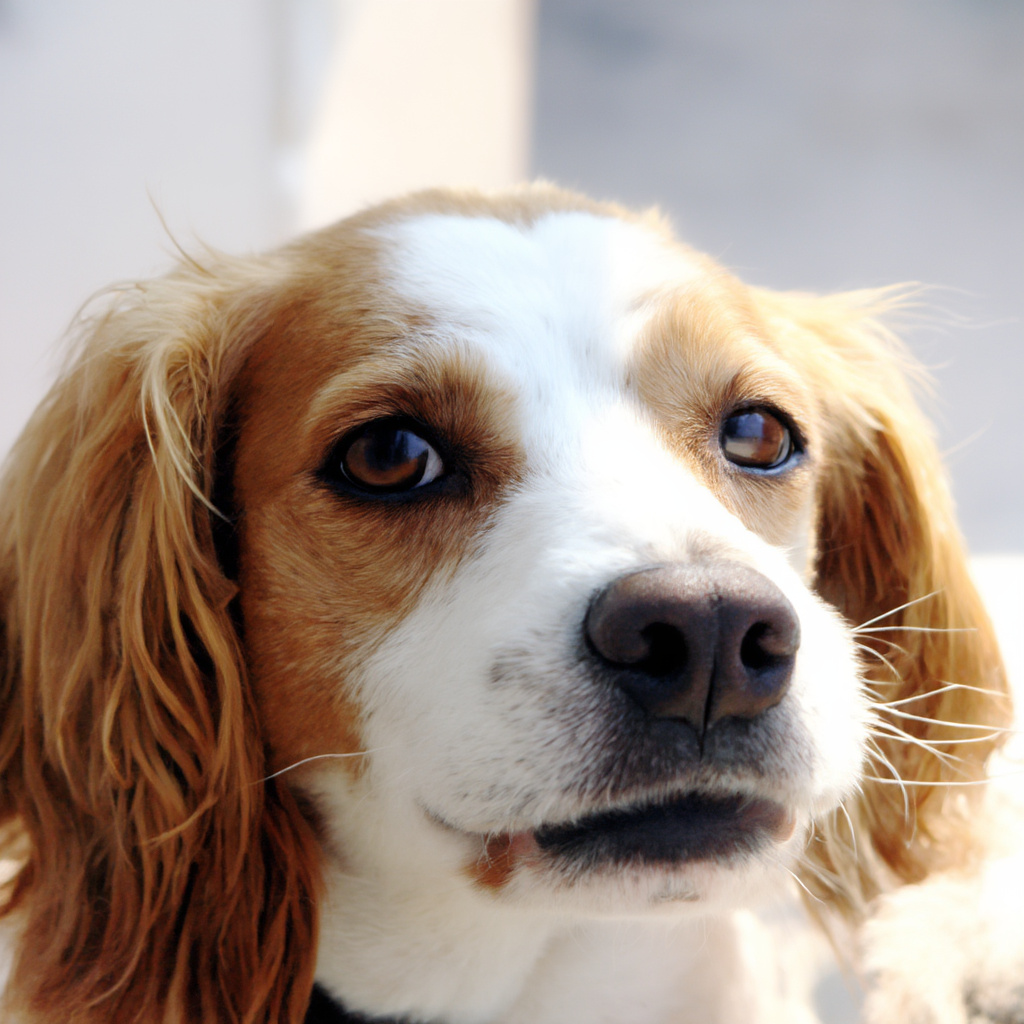} \\
     & \textbf{0.0132 bpp} & \textbf{0.0140 bpp} & \textbf{0.0132 bpp} & \textbf{0.0132 bpp} \\[2pt]
  \end{tabular}
  \caption{Turbo-DDCM with FLUX.1-dev (base) and Ours at the same $M = 100$, the lowest point of the curves: whole
  $1024 \times 1024$ images at full resolution (zoom in to see the details), one per column. Original: the input of both codecs, the central square of the image resized to $1024 \times 1024$. The images, chosen for their varied content,
  are not among those used for the choices on FLUX. Under each image: its bpp (ideal code length, as for all FLUX results).}
  \label{fig:supp_flux_qual}
\end{figure*}

The metrics of the previous sections are averages. Here we show decoded frames of the three codecs to which we apply the method:
the text-to-video variant of GVCC (Fig.~\ref{fig:supp_qualitative}), its FLF2V variant (Fig.~\ref{fig:supp_flf2v_frames}) and
Turbo-DDCM with FLUX (Fig.~\ref{fig:supp_flux_qual}). In each case, Ours is compared with the codec it builds on at the
same $M$, so the two are decoded from the same number of atoms and ours spends fewer bits.

\paragraph{Frames.}
The two codecs look alike. Both reproduce the content and the colours of the original, while the fine textures, such as faces,
feathers and fur, are generated: they are plausible but differ from the original and between the two codecs. Ours reaches this
with fewer bits, as the bpp under each frame shows.
For the text-to-video variant we also show VVC and DCVC-RT, at the operating point whose rate is closest to ours (Tab.~\ref{tab:supp_points}).
At these rates they lose the details, such as the face of the jockey, the skin, the water and the people on the boat, which both
generative codecs keep. The generative codecs have a much lower LPIPS, and a lower PSNR on most sequences, as expected from a
codec that generates the details instead of reproducing them.

\paragraph{Videos.}
The archive contains the code of the codec and of the evaluation in \texttt{code/} (see its \texttt{README.md}), and videos for
the two video codecs, for three sequences each (Beauty, Bosphorus and HoneyBee):
\path{videos/beauty_M100.mp4}, \path{videos/bosphorus_M100.mp4} and \path{videos/honeybee_M100.mp4} for the
text-to-video variant ($M{=}100$), and \path{videos/flf2v_beauty_M128.mp4}, \path{videos/flf2v_bosphorus_M128.mp4} and
\path{videos/flf2v_honeybee_M128.mp4} for FLF2V ($M{=}128$). Each video shows, side by side, the same $960 \times 540$ crop
at native resolution of the original, of the codec with the lexicographic code and of ours, for the first six GOPs, with the bpp
of the whole sequence above each panel. UVG is recorded at 120~fps and the videos play at 30~fps, four times slower than real
time. The GOP boundaries fall every 33 frames for the text-to-video variant and every 32 for FLF2V, which joins the GOPs by
dropping the shared frame. All the videos are re-encoded with H.264 (CRF~18), in the same way for every codec, to keep the archive small.

\section*{LLM Usage Statement}
This work was carried out with the help of two LLMs, Claude (Anthropic) and ChatGPT (OpenAI).
For the method, we discussed with Claude the probability model of \cref{sec:code} and the choice of the reference used for the prediction.
For the experiments, Claude assisted in coding the codec and the evaluation pipeline, \ie, metrics, BD-rates and plots.
For the paper, both tools suggested drafts and rewordings of the text; Claude also proposed and checked bibliographic entries, flagged inconsistencies in the notation and helped prepare the figures.
The idea of predicting the residual from the sampling trajectory and of making the atom selection rate-aware comes from the authors, who also designed the experiments and drew the conclusions.
The authors checked every derivation, figure and reference, and reviewed and tested the code end to end; they are fully accountable for the paper.

{
    \small
    \bibliographystyle{ieeenat_fullname}
    \bibliography{main,supp}
}
\end{document}